\documentclass[pdflatex,sn-mathphys-num]{sn-jnl}

\usepackage[T1]{fontenc}
\usepackage[utf8]{inputenc}
\usepackage{graphicx}
\usepackage{multirow}
\usepackage{amsmath,amssymb,amsfonts}
\usepackage{bm}
\usepackage{mathrsfs}
\usepackage[title]{appendix}
\usepackage{xcolor}
\usepackage{textcomp}
\usepackage{manyfoot}
\usepackage{booktabs}
\usepackage{adjustbox}
\usepackage{xurl}

\newcommand{\fpm}[2]{#1\,$\pm$\,#2}
\newcommand{\bfpm}[2]{\textbf{#1\,$\pm$\,#2}}

\begin{document}

\title{Comparing Blind Restoration and Image-to-Video Generation for Identity Verification under Face Degradation}

\author[1]{\fnm{Yen} \sur{Nguyen Thi}}
\author[1]{\fnm{Huyen} \sur{Dao Thi}}
\author[1]{\fnm{Hieu} \sur{Vu Dinh}}
\author[1]{\fnm{Cong} \sur{Tran}}
\author[1]{\fnm{Nam} \sur{Vu Hoai}}
\author*[2]{\fnm{Hassan} \sur{Ugail}}\email{h.ugail@bradford.ac.uk}

\affil[1]{\orgdiv{Posts and Telecommunications Institute of Technology},\orgaddress{\street{}\city{}\postcode{}\state{} \country{Vietnam}}}

\affil*[2]{\orgdiv{Centre for Visual Computing and Intelligent Systems}, \orgname{University of Bradford},\orgaddress{\street{} \city{}\postcode{}\state{}\country{United Kingdom}}}

\abstract{
Severe image degradation undermines the reliability of automatic face verification. In this paper, we compare two inference paradigms that produce verification-relevant facial representations from synthetically degraded images. Blind face restoration, represented by GFPGAN, OSDFace and CodeFormer, returns a single restored image, whereas image-to-video generation, represented by Wan 2.1 and Wan 2.2, returns a short sequence from which one frame is taken. We test the outputs against an independent clean image of the same identity from Labeled Faces in the Wild, using ArcFace and FaceNet512 embeddings, across five degradation types, three severity levels and two pose protocols on 250 identities. We score every cell against all cross-identity impostor pairs with threshold-independent measures. We note that image-to-video generation does not hold a general advantage, exceeding OSDFace in 14 of 96 matched comparisons. However, restoration is stronger under severe low light, reaching an area under the curve of 0.838 against 0.628, while generation retains a modest edge under Gaussian blur, and severe motion blur is a near tie whose direction depends on the recognition backbone. Under mild corruption, processing of either kind falls below the unprocessed image in 47 per cent of comparisons, declining to 4 per cent at the severest level. Rank-1 identification nevertheless collapses for every pipeline, and most outputs lie closer to another identity than to the correct one. We conclude that the apparent advantage of video generation is largely a product of evaluation design, and that verification compatibility should not be read as identity recovery.
}


\maketitle

\section{Introduction}\label{sec:intro}

Face recognition has become one of the most visible successes of deep learning applied to visual computing. On clean, well-framed portraits, modern systems match or exceed human accuracy, and confirming whether two good photographs show the same person is now largely a solved problem. The difficulty begins when the imagery is poor. Surveillance archives, compressed video streams and low-light captures seldom yield the kind of picture on which such systems are benchmarked, and it is in those settings that an identity decision is most likely to matter.

What degradation removes is the fine structure on which identity representations depend, and the loss is rarely cosmetic. Once it becomes severe, the evidence separating one person from another may be largely absent from the observation. Therefore, any method that appears to restore that evidence is supplying detail from its learned prior rather than from the photograph.

The standard response to this problem is blind face restoration. Methods such as GFPGAN \cite{gfpgan}, CodeFormer \cite{codeformer} and OSDFace \cite{osdface} combine learned facial priors with adversarial or diffusion-based generation, and the field is well documented in surveys and benchmarks \cite{lisurvey,zhangbenchmark}. It must be noted, however, that plausibility and identity correctness are separate properties. A model with a strong facial prior can synthesise a sharp and entirely natural face belonging to nobody in particular, or worse, to somebody else \cite{vqfr}. Where the output feeds an identity representation rather than a human viewer, that failure carries more weight than any perceptual shortcoming \cite{wangdeng2021}.

Meanwhile, an unrelated line of work has produced large image-to-video generation models, developed with no restoration purpose in view. Such systems produce temporally coherent sequences from a single conditioning image \cite{videodiffsurvey}. What makes them interesting here is a structural coincidence rather than any design intent. To render the same face at every position of a sequence, the model must hold a stable facial configuration along its latent trajectory, even though identity appears nowhere in its training objective. Whether that incidental constraint yields representations capable of surviving verification under heavy degradation is the question we consider here.

We address this through a controlled comparison, and the level at which the comparison is made matters. A restoration model returns one image per degraded input, whereas a video model returns a sequence from which some rule must select a frame. Allowing the video model to choose the best of many candidates while the restoration model must live with its only output would confound generation quality with the benefit of repeated attempts. We therefore take a fixed temporal position as the primary Wan condition, so that every pipeline contributes exactly one candidate per input, and we report detector-based and random selection separately in order to measure what selection itself contributes.

The degradations shape this framing further. We apply corruptions synthetically under a controlled protocol, following the tradition of common-corruption robustness benchmarking \cite{hendrycks2019}, and each model runs on released weights with no adaptation to the corrupted distribution. Since no target-domain data update any model, the study belongs to domain generalisation rather than domain adaptation \cite{domaingen,domainadapt}. What we measure is the zero-shot behaviour of pretrained generative systems once the observation distribution departs from the clean imagery that formed their priors, and earlier work on classification under quality distortion has shown that such departures alter downstream decisions in ways perceptual inspection does not reveal \cite{dodge2019}.

Our contributions are of two kinds. The first is empirical, namely a degradation-resolved comparison of the two paradigms on 250 identities across five degradation types, three severity levels, two pose protocols and two recognition backbones. Five pipelines are evaluated under matched output budgets and scored with threshold-independent measures against all cross-identity impostor pairs, which shows where each paradigm is comparatively strong, where both fail, and where processing of any kind proves counterproductive. We further ask whether a verified output is the right identity in a retrieval sense, and find that it frequently is not. Controlled conditioning and temporal interventions accompany this and describe, in observational terms, which inputs the output identity follows.

The second consists of evaluation lessons emerging from the first. Four design choices turn out to govern what may be concluded, namely which recognition backbone scores the output, how many candidate outputs each pipeline is permitted, whether the pose protocol holds the task fixed across methods, and which severity regime is examined. Taken together they account for most of the advantage that image-to-video generation appeared to hold, which is the central lesson we draw. No superior paradigm emerges, and the study is not constructed to produce one. What we offer instead is a description of the conditions under which either performs well, together with the choices any subsequent comparison would need to fix.

\section{Related work}\label{sec:related}

Three bodies of literature bear on this work and have developed largely independently, covering the restoration of degraded facial images, video restoration and generation, and the identity representations and evaluation practices by which any such system is judged. In each case we indicate which methods we evaluated and which are mentioned only for context.

\subsection{Blind face restoration and generative facial priors}\label{sec:rel-restoration}

Blind face restoration recovers a high-quality facial image when the degradation operator is unknown. The problem is ill-posed by construction, since many clean images are consistent with one corrupted observation, and progress has largely consisted of finding better ways to constrain that ambiguity. Li et al. \cite{lisurvey} trace the movement of the field from non-blind formulations towards blind settings, while Zhang et al. \cite{zhangbenchmark} contribute benchmark datasets and analyse the gap between synthetic and real degradation, which bears directly on the protocol we adopt.

Most strategies constrain the problem by borrowing structure from a pretrained generator. GFPGAN \cite{gfpgan} illustrates the idea, fusing features from the degraded input with the latent features of a pretrained StyleGAN2 generator \cite{stylegan2} through channel-split spatial feature transform layers, and the same intuition is formalised by GLEAN \cite{glean} as a generative latent bank. A discrete alternative replaces the continuous prior with a learned dictionary, as in VQFR \cite{vqfr} and in CodeFormer \cite{codeformer}, which casts restoration as codebook lookup with a transformer, while RestoreFormer++ \cite{restoreformerpp} attends to undegraded key-value pairs drawn from a high-quality prior.

More recently, diffusion models have supplied priors of their own. DifFace \cite{difface} restores through diffused error contraction, Chen et al. \cite{diffusionprior} adopt a generative diffusion prior for real-world degradation, and DR2 \cite{dr2} deploys diffusion explicitly as a degradation remover ahead of enhancement. VSPBFR \cite{vspbfr} further explores input-adaptive prior guidance by learning visual style prompts from degraded observations, allowing the generative prior to be steered according to the input rather than applied uniformly. Of particular relevance here is OSDFace \cite{osdface}, which compresses this family into a single sampling step by combining a visual representation embedding module with a denoising backbone inherited from latent diffusion \cite{ldm}.

Running alongside is a smaller literature evaluating enhancement against a recognition objective rather than a perceptual one, to which the present study belongs. Ugail et al. \cite{ugail2026} apply a latent diffusion pipeline as preprocessing for forensic face recognition, reporting directionally consistent improvement under both ArcFace and FaceNet512, and Section \ref{sec:discussion} returns to that result. Of the methods surveyed, we evaluate GFPGAN, OSDFace and CodeFormer as representatives of the adversarial, diffusion and discrete branches respectively, the remainder appearing as context only.

\subsection{Video restoration, video generation and identity-aware synthesis}\label{sec:rel-video}

Since the systems we evaluate generate video, our setting must be distinguished from restoration performed on video observations. EDVR \cite{edvr} aggregates information across neighbouring frames using deformable alignment, BasicVSR++ \cite{basicvsr} improves propagation and alignment, Wang et al. \cite{videobfr} benchmark the extension of blind face restoration to video, and SVFR \cite{svfr} offers a unified framework. In all of these the additional frames are genuine observations, so temporal aggregation supplies information absent from any single frame.

Nothing of that kind occurs here. Our video models receive one degraded image and generate a sequence from it, and no further observation of the subject enters the pipeline. Whatever benefit appears cannot be attributed to extra measurement, and a generated sequence is more accurately understood as imposing a spatio-temporal prior on the reconstruction.

On the generative side, VideoCrafter2 \cite{videocrafter2} represents general-purpose video diffusion and is mentioned for context alone. The systems we evaluate come from the Wan family \cite{wan21,wan22}, which provides large-scale open image-to-video models with a video variational autoencoder and explicit image conditioning. Identity preservation has also been built directly into video generation by a parallel line of work, with ConsisID \cite{consisid} using frequency decomposition and MagicMirror \cite{magicmirror} preserving a reference identity within a video diffusion transformer. Neither is an equivalent of the models tested here, which carry no identity-preservation objective.

\subsection{Identity representations, robustness and evaluation practice}\label{sec:rel-eval}

Whatever produces the restored or generated image, the judgement of whether identity survives rests with a recognition system, and our evaluation relies on deep embeddings rather than pixel-level comparison \cite{wangdeng2021}. ArcFace \cite{arcface} introduces an additive angular margin yielding strong separation between identities, while FaceNet \cite{facenet} established the triplet-trained embedding from which the FaceNet512 representation descends. Face localisation comes from RetinaFace \cite{retinaface}, used for alignment and for frame selection, the FaceNet512 implementation is that of the DeepFace framework \cite{deepface}, and the identities come from the LFW corpus \cite{lfw}.

The logic of our protocol is derived from the robustness literature. Hendrycks and Dietterich \cite{hendrycks2019} argue for evaluation against controlled corruption families at graded severities rather than a single nominal test set, and Section \ref{sec:setup} follows that principle. Since quality distortions affect human and network classification differently \cite{dodge2019}, we report evaluator sensitivity rather than treat one backbone as speaking for all. Zhou et al. \cite{domaingen} distinguish domain generalisation from adaptation \cite{domainadapt}, which matters because no model here is adapted to the degraded distribution. For reporting, Fawcett \cite{fawcett2006} gives the standard treatment of receiver operating characteristic analysis, and the bootstrap procedure follows Efron \cite{efron1979}. Fidelity measures such as SSIM \cite{ssim} and LPIPS \cite{lpips} were not computed, and Section \ref{sec:limitations} discusses them in that light.

\section{Evaluated pipelines}\label{sec:pipelines}

\begin{figure*}[htbp]
\centering
\includegraphics[width=0.96\textwidth]{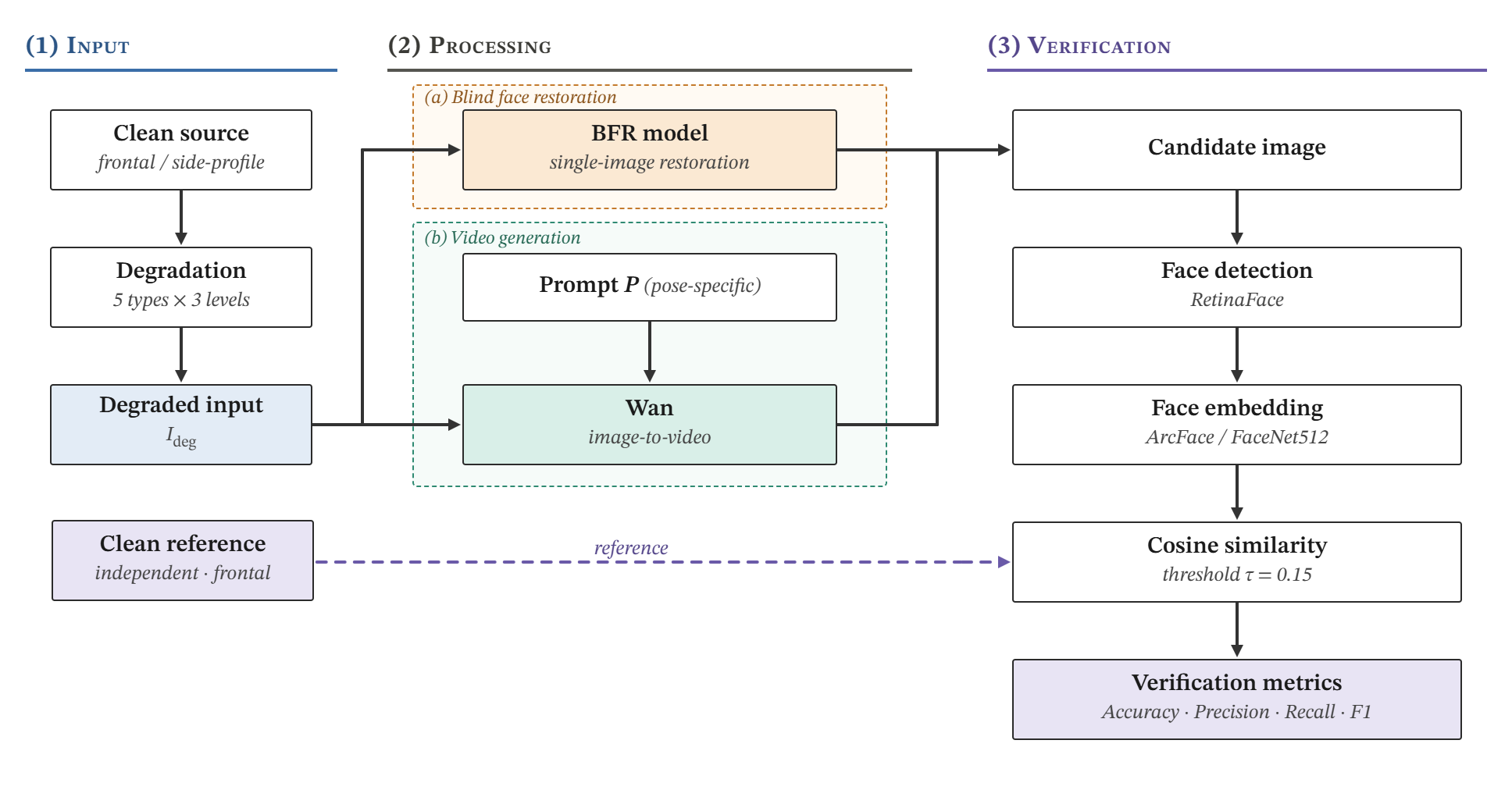}
\caption{Overview of the evaluation framework. A clean source image is degraded under one of five corruption families at one of three severity levels, and the degraded image is then passed either to a blind face restoration model, which returns a single image, or to an image-to-video model, which is driven by a pose-specific prompt and returns a short sequence from which one frame is taken. Every candidate image, whatever produced it, passes through the same detection, alignment and embedding path before being compared against an independent clean reference of the same identity}
\label{fig:pipeline}
\end{figure*}

We describe here the four pretrained systems we evaluate, two from each paradigm, together with the way the video pipelines are prompted and the rule by which a single frame is extracted from each sequence. None was fine-tuned, retrained or adapted in any way, so what we observe is the zero-shot behaviour of released models under a distribution shift induced by degradation.

\subsection{Blind face restoration models}\label{sec:sisr}

We take representatives of the three technical branches described above. GFPGAN \cite{gfpgan} stands for the adversarial branch, fusing features from the low-quality input with the latent features of a pretrained StyleGAN2 generator \cite{stylegan2}. Its training combines reconstruction, adversarial, facial-component and identity losses, so that the output is at once faithful, realistic and recognisable. The diffusion branch is represented by OSDFace \cite{osdface}, in which a visual representation embedding module converts the degraded input into visual prompts and a denoising backbone inherited from latent diffusion \cite{ldm} completes restoration in a single sampling step, retaining the strength of a diffusion prior without the cost of iterative sampling. The discrete branch is represented by CodeFormer \cite{codeformer}, which casts restoration as codebook lookup with a transformer and exposes a fidelity weight controlling the balance between realism and faithfulness to the observation. We run it at a fidelity weight of 0.5 without upscaling. We use official released weights and default configurations throughout.

What matters for the comparison is that each returns exactly one image per degraded input, which passes unaltered to the verification pipeline. There is nothing to select from and nothing to discard.

\subsection{Image-to-video generation and its conditioning streams}\label{sec:videogen}

Wan 2.1 \cite{wan21} and Wan 2.2 \cite{wan22} are large-scale video diffusion models trained for general-purpose synthesis from images and text. Neither was designed for face restoration and neither carries an identity-preservation objective, so their inclusion rests on a structural difference between the paradigms. For a single-image restoration model, inverting an ill-posed degradation from one observation is the whole of the task, whereas a video diffusion model faces the additional obligation of rendering a geometrically coherent face at every position of a sequence, and meeting it holds the latent trajectory near a stable facial configuration.

Since the interventions reported later manipulate the conditioning streams individually, we set out how they are formed. Given a degraded input image $I_{\text{deg}}$ and a text prompt $P$, the model generates a sequence of $T$ frames,
\begin{equation}
    \{V_t\}_{t=1}^{T} = g_{\phi}\!\left(I_{\text{deg}},\, P\right)
    \;\in\; [0,1]^{T \times H' \times W' \times 3},
    \label{eq:wan_gen}
\end{equation}
where $g_{\phi}$ denotes the temporal diffusion model with parameters $\phi$, operating in a sixteen-channel spatio-temporal latent space, $V_t$ is the frame generated at temporal position $t$, and $H'$ and $W'$ are the spatial output dimensions. The conditioning signals are projected into separate latent spaces and combined inside the denoising network,
\begin{align}
    e_{\text{text}}   &= \operatorname{umT5}(P)
                         \;\in\; \mathbb{R}^{D}
                         \label{eq:etext} \\[2pt]
    e_{\text{img}}    &= \operatorname{CLIP}(I_{\text{deg}})
                         \;\in\; \mathbb{R}^{D_{\text{clip}}}
                         \label{eq:eimg} \\[2pt]
    e_{\text{latent}} &= \operatorname{WanVAE}_{\!\text{enc}}(I_{\text{deg}})
                         \;\in\; \mathbb{R}^{16 \times H/8 \times W/8}
                         \label{eq:elatent} \\[2pt]
    Z_0               &= E_{\text{temp}}(I_{\text{deg}})
                         \;\in\; \mathbb{R}^{16 \times T \times h \times w},
                         \quad h = \tfrac{H}{8},\; w = \tfrac{W}{8}.
                         \label{eq:z0}
\end{align}

In the text stream of Equation \ref{eq:etext}, the umT5 encoder converts the prompt into embeddings entering each diffusion transformer block by cross-attention, governing motion and high-level appearance. Equation \ref{eq:eimg} carries the global visual stream, in which a pretrained CLIP image encoder \cite{clip} encodes the degraded image and the embedding propagates through the cross-attention layers as global context. Since CLIP operates on holistic semantics rather than local texture, this stream continues to supply a stable appearance signal after fine detail has been corrupted, though whether it also carries identity is left open for the interventions of Section \ref{sec:interventions} to examine. The spatial latent stream of Equation \ref{eq:elatent} compresses the degraded input by a factor of eight in each spatial dimension through the Wan variational autoencoder, retaining structural information such as facial geometry and skin texture. Temporal initialisation follows in Equation \ref{eq:z0}, where the temporal encoder expands that latent across all $T$ positions, the seed position receiving the encoded input latent while the remainder start at zero.

\subsection{Pose-conditioned prompting and representative-frame selection}\label{sec:prompt}

Two further components complete the video pipeline, namely the prompt that drives generation and the rule that selects a frame from the sequence. Both are fixed in advance and applied uniformly.

No single instruction serves both input poses, since a head-rotation instruction applied to an already frontal face would introduce unnecessary motion and risk distorting facial structure. We therefore use two templates sharing an identity-anchoring preamble and differing only in the motion specified. Side-profile inputs receive a prompt directing the subject to rotate the head slowly towards the camera, ending in a direct frontal gaze, while the frontal template asks for a frontal pose held with subtle micro-expressions such as gentle breathing and spontaneous blinking.

This practical choice governs the interpretation of every side-pose result below. Under that protocol the Wan pipeline is evaluated as a pose-canonicalised identity-generation system, and its output is not equivalent to the same-pose output of the restoration methods. What the comparison examines there is whether the pipeline yields a frame verifiable against an independent clean reference, not whether it reconstructs the original profile more faithfully. The frontal setting affords the more direct comparison.

Frame selection must be deterministic if the evaluation is to be reproducible. We exclude the first and last quarters of the sequence, which carry warm-up and late-sequence artefacts, and within the remaining central region select the frame of highest RetinaFace \cite{retinaface} detection confidence,
\begin{equation}
    f_{\text{best}} = \mathop{\arg\max}_{t \,\in\, \mathcal{C}}
    \;\operatorname{RetinaFace}(V_t),
    \label{eq:frame_sel}
\end{equation}
where $\mathcal{C}$ denotes the candidate set surviving temporal trimming. Detection confidence reflects the completeness and geometric clarity of the detected face region and is computed from the model output alone, so no information from the reference enters the selection, and the frame chosen is not in general the temporal midpoint.

This procedure has a consequence bearing on every comparison in the paper. Detector-based selection gives the video pipeline access to eighteen candidate frames, whereas the restoration methods produce one output and must live with it. A frame chosen as the maximum of a detection-confidence score is not a random draw, and that confidence is associated with frontalness, sharpness, facial completeness and alignment quality, each of which also assists the embedding downstream.

We therefore adopt a fixed temporal position, frame nine of eighteen, as the primary Wan condition throughout the results, so that every pipeline contributes exactly one candidate per input and the comparison is matched on output budget. Detector-based selection and a uniformly drawn random frame are retained as secondary conditions, and the difference between them is what allows the contribution of selection to be measured directly in Section \ref{sec:res-selection}. Every comparison with the restoration models in Section \ref{sec:res-frontal} uses the fixed frame.

\section{Experimental setup}\label{sec:setup}

We now set out the framework within which the systems are compared, covering the dataset and the formation of verification pairs, the degradation operators, the recognition backbones and evaluation measures, the implementation details, the two controlled interventions, and a statement of what the reported numbers estimate.

\subsection{Dataset and verification protocol}\label{sec:dataset}

Our experiments use the Labeled Faces in the Wild corpus \cite{lfw}, which holds more than thirteen thousand images of over five thousand identities with natural variation in pose, illumination, expression and background. From it we select 250 identities, each represented by four distinct clean images, comprising a frontal source with its own reference and a side-profile source with its own reference. Degraded inputs are produced from the two sources, one per pose protocol, while each reference serves solely as the identity anchor within its own protocol. All 250 identities appear in both protocols and each reference is frontal by design, with no image reused across roles or protocols.

Keeping each reference separate from its source is what prevents information leakage, since a reference is never derived from its own source, never degraded, and never passed through any model. Had we compared a restored image against the photograph from which it was degraded, a high score could be obtained simply by reconstructing that photograph well, whether or not identity had been preserved. As matters stand, verification measures whether the output preserves identity across an independent view of the person.

Four terms recur throughout. The clean source is the image before degradation, which functions as a control rather than an upper bound and is distinct from the reference. Applying a degradation operator to the source produces the degraded input, and that same input evaluated directly, though passed through the identical detection, alignment and embedding path used elsewhere, is reported as unprocessed. Restored output covers the image returned by a restoration model and, for the video models, the frame taken from the generated sequence, while reference denotes the independent clean image used only for verification.

Verification is posed as matching between a candidate and a reference. A genuine pair compares the candidate image of an identity with that identity's own reference, giving 250 genuine pairs per cell. Impostor pairs are not sampled. We instead evaluate every valid cross-identity comparison, which yields 62{,}250 impostor pairs in each cell. An exhaustive negative set places every pipeline on an identical and fully determined pair set within a cell, and it allows the impostor tail to be characterised at the low false accept rates that govern operational risk, which a drawn sample of a few negatives per identity cannot support.

One property of the design follows directly from this choice. Because the control images do not change when the degradation label changes, and because the impostor set is exhaustive rather than drawn, the clean-source control attains an identical value in every cell of a given pose and backbone. Any row-to-row variation in such a control would be an artefact of impostor sampling rather than a property of the data, and the exhaustive construction removes it.

Failures to produce an embedding are treated as part of end-to-end performance rather than excluded. When detection or alignment fails on a candidate image, that genuine attempt is counted as a non-match, so every reported rate is computed over all 250 attempts. We report the failure rates themselves in Section \ref{sec:res-reliability}, since they differ by two orders of magnitude between pipelines and are a result in their own right.

\subsection{Degradation protocol}\label{sec:degradation}

Following the practice of testing robustness against controlled corruption families at graded severities rather than a single nominal condition \cite{hendrycks2019}, we apply five families at three levels each, spanning different kinds of information loss since blur, resampling, impulse noise and illumination failure damage an image in quite different ways. Gaussian blur convolves the image with an isotropic kernel of standard deviation ten, twelve and fifteen pixels. For motion blur the kernel is linear, of length twelve, twenty-two and thirty-five pixels, at an angle drawn uniformly between zero and one hundred and eighty degrees. Down-up scaling reduces the image by a factor of five, eight or twelve before bicubic interpolation restores the original size. Salt-and-pepper noise flips each pixel to black or white with probability 0.005, 0.012 and 0.025. Low light combines an illumination-reduction transform with Poisson noise, the parameter pairs being 0.25 and 90.0, then 0.10 and 30.0, then 0.05 and 15.0.

\begin{figure*}[htbp]
    \centering
    \begin{minipage}{0.16\linewidth}
        \centering
        \includegraphics[width=\linewidth]{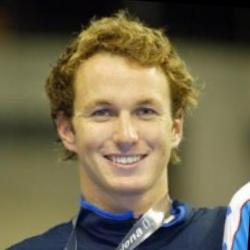}\\
        \vspace{4pt} \textbf{\small (a)}
    \end{minipage}\hfill
    \begin{minipage}{0.16\linewidth}
        \centering
        \includegraphics[width=\linewidth]{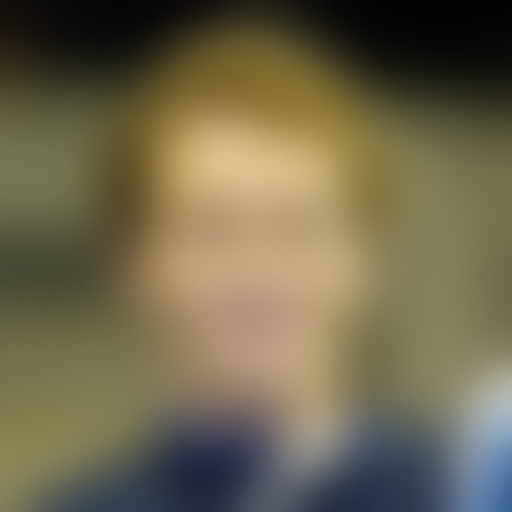}\\
        \vspace{4pt} \textbf{\small (b)}
    \end{minipage}\hfill
    \begin{minipage}{0.16\linewidth}
        \centering
        \includegraphics[width=\linewidth]{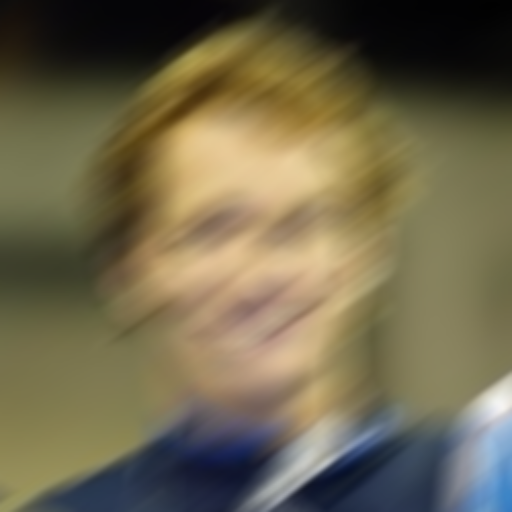}\\
        \vspace{4pt} \textbf{\small (c)}
    \end{minipage}\hfill
    \begin{minipage}{0.16\linewidth}
        \centering
        \includegraphics[width=\linewidth]{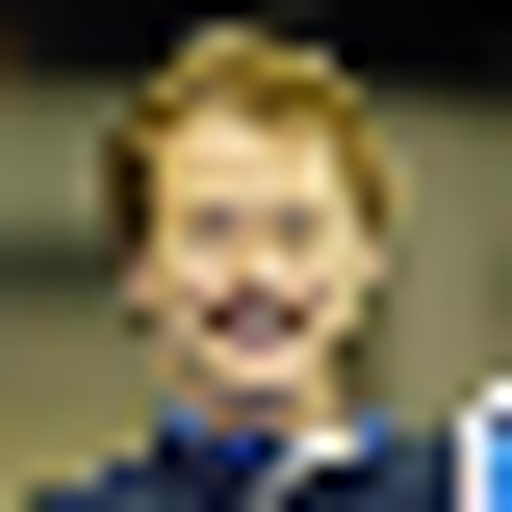}\\
        \vspace{4pt} \textbf{\small (d)}
    \end{minipage}\hfill
    \begin{minipage}{0.16\linewidth}
        \centering
        \includegraphics[width=\linewidth]{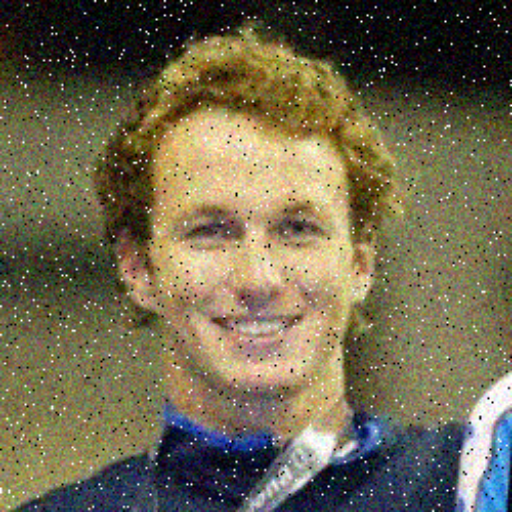}\\
        \vspace{4pt} \textbf{\small (e)}
    \end{minipage}\hfill
    \begin{minipage}{0.16\linewidth}
        \centering
        \includegraphics[width=\linewidth]{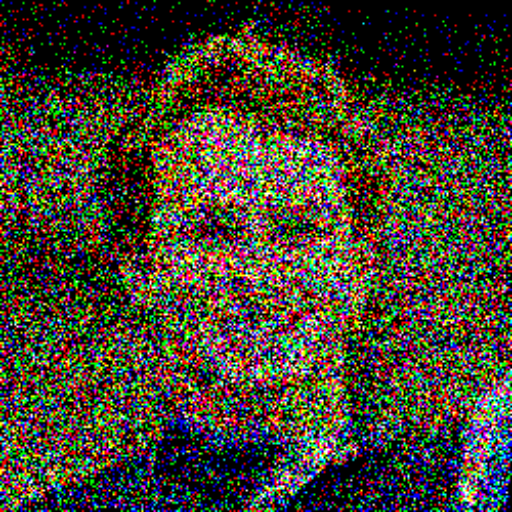}\\
        \vspace{4pt} \textbf{\small (f)}
    \end{minipage}

    \vspace{8pt}

    \begin{minipage}{0.16\linewidth}
        \centering
        \includegraphics[width=\linewidth]{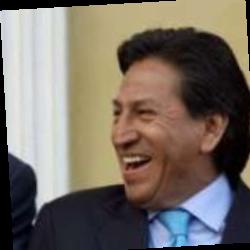}\\
        \vspace{4pt} \textbf{\small (g)}
    \end{minipage}\hfill
    \begin{minipage}{0.16\linewidth}
        \centering
        \includegraphics[width=\linewidth]{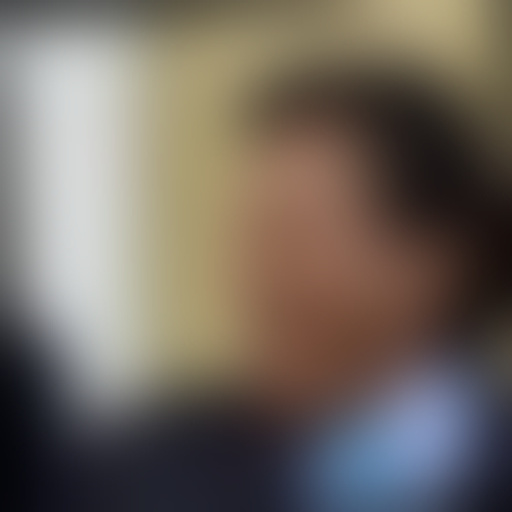}\\
        \vspace{4pt} \textbf{\small (h)}
    \end{minipage}\hfill
    \begin{minipage}{0.16\linewidth}
        \centering
        \includegraphics[width=\linewidth]{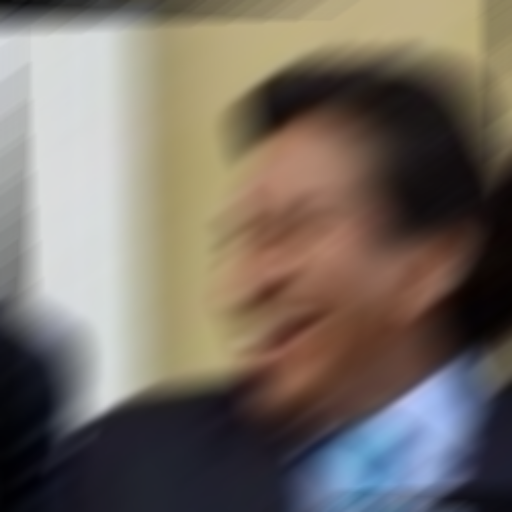}\\
        \vspace{4pt} \textbf{\small (i)}
    \end{minipage}\hfill
    \begin{minipage}{0.16\linewidth}
        \centering
        \includegraphics[width=\linewidth]{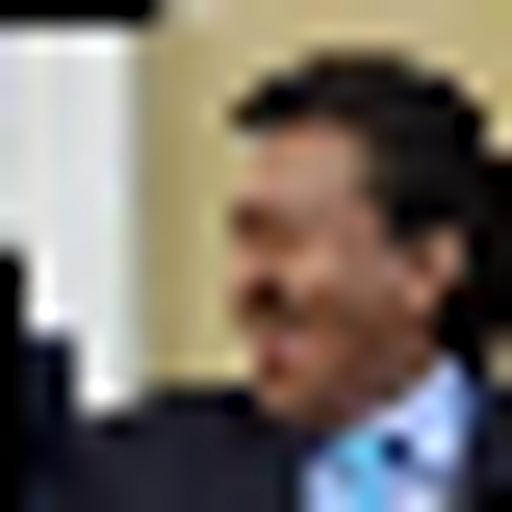}\\
        \vspace{4pt} \textbf{\small (j)}
    \end{minipage}\hfill
    \begin{minipage}{0.16\linewidth}
        \centering
        \includegraphics[width=\linewidth]{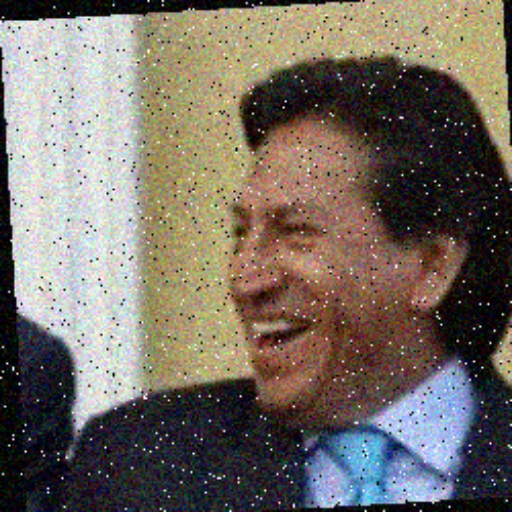}\\
        \vspace{4pt} \textbf{\small (k)}
    \end{minipage}\hfill
    \begin{minipage}{0.16\linewidth}
        \centering
        \includegraphics[width=\linewidth]{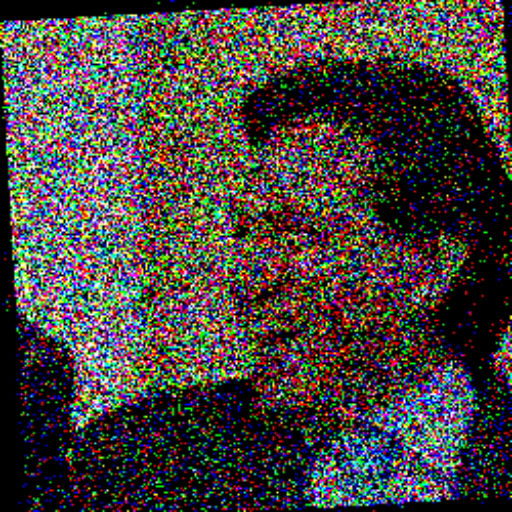}\\
        \vspace{4pt} \textbf{\small (l)}
    \end{minipage}

    \caption{Effects of image degradation on face images across two input pose protocols. The top row shows the frontal protocol, with (a) the clean source image and then Gaussian blur (b), motion blur (c), down-up scaling (d), salt-and-pepper noise (e) and low-light degradation (f). The bottom row shows the side-profile protocol, with (g) the clean source image followed by the corresponding degradations (h) to (l). All degraded panels are shown at the highest configured severity level}\label{fig:degradation_effects}
\end{figure*}

Figure \ref{fig:degradation_effects} shows each corruption at its highest severity under both protocols. One point should be clear before the results are read. Severity levels were parameterised independently within each family and were not calibrated to be equally difficult across families. Gaussian blur in particular is already severe at its lowest configured level, a fact which surfaces directly in the results below.

\subsection{Recognition backbones, evaluation measures and uncertainty}\label{sec:recognition}

Every candidate image is finally judged by a recognition system, and that choice turns out to matter a good deal. ArcFace \cite{arcface} provides our primary representation, implemented through the InsightFace \texttt{buffalo\_l} model with RetinaFace detection \cite{retinaface} and a ResNet-50 backbone, matching by cosine similarity between L2-normalised embeddings. To establish whether the conclusions depend on this choice, we repeat the entire evaluation on identical data and outputs using the FaceNet512 representation of the DeepFace framework \cite{deepface}, a particular five hundred and twelve dimensional implementation of the triplet-trained embedding introduced by Schroff et al. \cite{facenet} rather than the original released model, carrying its own detector, alignment path and normalisation.

A natural way to summarise verification performance is to fix a cosine threshold and report accuracy or F1 at that value, and much of the restoration literature does exactly this. We avoid it for two reasons. The first is conceptual. A threshold-dependent measure confounds the quality of a pipeline with the placement of an operating point, and a single raw cosine value cannot occupy the same position on two different score distributions. Table \ref{tab:eer_analysis} makes the difficulty plain, since the equal error rate operating point for Wan 2.1 falls at 0.061 under ArcFace and 0.156 under FaceNet512, with the clean control at 0.201 and 0.413 respectively. A threshold that is balanced for one representation is therefore badly placed for the other, and the resulting scores say as much about that placement as about the pipelines being compared.

The second reason is empirical. In the course of this study we computed F1 at a fixed threshold alongside the measures reported here, and found it unstable, moving by as much as 0.67 in cells where the area under the curve moved by 0.0005. The instability arises because a fixed-threshold score depends jointly on the composition of the impostor set and on the treatment of candidates for which no embedding can be produced, neither of which has any bearing on how well identity was preserved. A measure that sensitive to bookkeeping is not a sound basis for comparing pipelines.

We therefore report threshold-independent and operational measures throughout. The area under the receiver operating characteristic curve summarises separability across all operating points \cite{fawcett2006}, the equal error rate locates the point at which false acceptance equals false rejection, and the true accept rate at false accept rates of one per cent and one in a thousand describes behaviour in the regime that governs operational risk. We add closed-set rank-1 identification against the full gallery of 250 references, together with the genuine-to-nearest-impostor margin, in order to ask whether a verified output is in fact the correct identity rather than merely similar enough to pass. No threshold-dependent summary is used for any claim in what follows.

\begin{table}[htbp]
\centering
\caption{Equal error rate diagnostic, pooled across all degradation types, severity levels and poses and reported separately for each recognition architecture. The operating point denotes the similarity value at which the false acceptance rate equals the false rejection rate. These values are reported to show that the two representations occupy different regions of the cosine scale, which is why magnitudes are never compared between them}
\label{tab:eer_analysis}
\begin{tabular}{@{}lllll@{}}
\toprule
Architecture & Method & AUC & EER & Operating point \\
\midrule
\multirow{3}{*}{ArcFace}
 & Unprocessed  & 0.705 & 0.401 & 0.001 \\
 & Wan 2.1      & 0.830 & 0.249 & 0.061 \\
 & Clean source & 0.997 & 0.006 & 0.201 \\
\midrule
\multirow{3}{*}{FaceNet512}
 & Unprocessed  & 0.590 & 0.466 & 0.000 \\
 & Wan 2.1      & 0.745 & 0.324 & 0.156 \\
 & Clean source & 0.993 & 0.033 & 0.413 \\
\bottomrule
\end{tabular}
\end{table}

Magnitudes are accordingly interpreted only within a backbone. Comparison across the two is restricted to whether the same qualitative pattern appears, and never extends to the size of a difference. Uncertainty is estimated by bootstrap resampling \cite{efron1979} over one thousand iterations for every combination of model, pose, degradation and severity, with the 2.5th and 97.5th percentiles forming the reported interval. Intervals are computed for each estimate separately. We have not performed a paired test of the difference between two pipelines, so every comparative statement below describes point estimates, and the conclusions we draw from them are predominantly negative ones for which that treatment is conservative.

\subsection{Implementation details}\label{sec:implementation}

All five systems run on publicly released weights with default inference behaviour. GFPGAN uses the official v1.4 generator at fourfold upscaling with the standard channel-balance and identity settings, OSDFace runs in its released image-restoration configuration at a single sampling step on a Stable Diffusion 2.1 base in half precision, and CodeFormer runs at a fidelity weight of 0.5 without upscaling, all three at an output resolution of 512 by 512 pixels. The video pipelines use the Wan 2.1 and Wan 2.2 Image-to-Video 14B checkpoints with int8 quantised weights and thirty denoising steps, generating sequences of $T = 18$ frames at 480p and sixteen frames per second, identically for both models. Detection and alignment rely on RetinaFace as provided by the InsightFace \texttt{buffalo\_l} package, applied identically to every candidate image whatever pipeline produced it, and within a given setting all five pipelines receive the same degraded images.

A full replication requires more than this summary provides. The public repository accompanying the paper records the exact checkpoint filenames, release tags and commit hashes of all five systems, the sampler and guidance scale used for Wan inference, the quantisation library, every random seed, the complete text of both prompt templates and any negative prompt, the face crop dimensions, the policy invoked on detection failure, and the hardware and software versions. It also provides the degradation implementations, including kernel window sizes, the functional form of the low-light transform and its Poisson parameterisation, the treatment of colour range and clipping, and the seeds governing motion-blur orientation.

\subsection{Conditioning and temporal interventions}\label{sec:interventions}

The comparison so far treats each pipeline as a black box. Two further experiments look inside the video pipeline to ask what its output depends upon. Neither identifies a mechanism causally, and we report both as observational manipulations.

The first concerns the two visual conditioning streams of Equations \ref{eq:eimg} to \ref{eq:z0}. Since both carry information derived from the degraded input, it is not obvious which determines the identity of the face generated. We therefore define five conditions. B0 retains both streams from the same person and acts as reference. B1 replaces the latent by a zero tensor of identical shape before temporal initialisation, leaving the CLIP embedding intact. B2 computes the latent from a different identity while retaining the original CLIP embedding, placing the streams in conflict. B3 zeroes the CLIP embedding and retains the original latent, and B4 removes both, the text prompt being held constant throughout. Each condition is evaluated on 100 samples spanning both poses under downsampling and motion blur, with identity preservation measured as ArcFace cosine similarity to a clean reference of the original person. Samples in which no face is detected are reported separately as generation failures rather than scored as zero, so that structural collapse is not conflated with poor reconstruction.

The second intervention concerns the generated sequence. If the temporal constraint described in Section \ref{sec:videogen} is what holds the generated face near a stable configuration, its length ought to matter, and we vary it across five, nine, thirteen and eighteen frames over eight settings formed from two poses, two degradation types and two severities, with 100 samples each. Where the main pipeline reports one selected frame, this analysis computes metrics across all frames. Identity fidelity is captured by average embedding similarity, mean frame similarity and minimum frame similarity, and stability by the temporal standard deviation of per-frame similarity, by pairwise consistency averaged over all frame pairs, and by the absolute difference between first and last frames.

\subsection{Estimand and scope of comparison}\label{sec:estimand}

The quantity we estimate is narrower than the phrase identity preservation might suggest. For a given degradation family, severity, pose protocol and backbone, the measures describe how well the output of a complete inference pipeline separates the correct identity from all others when matched against an independent clean image of that person. Three features of the design bound what follows.

The first is the recognition representation. ArcFace and FaceNet512 occupy different regions of the cosine scale, so magnitudes are never compared between them and cross-backbone statements extend only to whether the same qualitative pattern appears. The second is the pose protocol, which holds the task fixed across methods under frontal input but not under side-profile input, where the video pipelines are prompted to rotate the head while the restoration pipelines are not. Results from that protocol are therefore reported as a separate application study and no method is marked as best within it. The third is inference, which is descriptive throughout for the reasons given in Section \ref{sec:recognition}.

A fourth feature that would otherwise bound the comparison is removed by design. Because every pipeline contributes one candidate per input, differences between them cannot be attributed to candidate multiplicity, and the contribution that multiplicity makes is measured separately in Section \ref{sec:res-selection}.

\section{Results}\label{sec:results}

The clean-source control attains an area under the curve of 1.000 under ArcFace in every cell, which confirms that the verification path is sound when the input is undamaged and that whatever follows is attributable to the degradation and to the systems applied to it. Results are organised around five questions. We ask first how the pipelines compare when each contributes one candidate per input, then how much frame selection contributes on its own, then whether processing is worthwhile at all under mild corruption, then whether a verified output is in fact the correct identity, and finally how the pipelines differ in reliability and cost. The side-profile protocol and the second recognition backbone follow, and the interventions close the section.

\subsection{Verification performance under a matched output budget}\label{sec:res-frontal}

\begin{figure*}[htbp]
    \centering
    \setlength{\tabcolsep}{1pt}
    \resizebox{0.97\textwidth}{!}{
    \begin{tabular}{c c}
        \begin{tabular}{c}
            \includegraphics[width=0.18\textwidth]{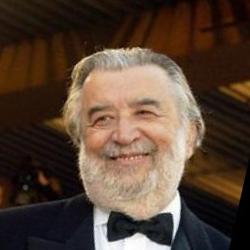} \\
            \textbf{Reference} \\[3mm]
            \includegraphics[width=0.18\textwidth]{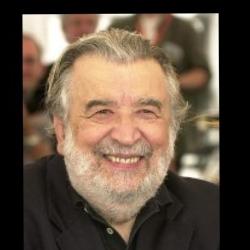} \\
            \textbf{Ground Truth}
        \end{tabular}
        &
        \begin{tabular}{c cccccc}
            & \textbf{Degraded Input} & \textbf{GFPGAN} & \textbf{OSDFace} & \textbf{CodeFormer} & \textbf{Wan 2.1} & \textbf{Wan 2.2} \\
            \\[2pt]
            \rotatebox{90}{\scriptsize \textbf{Motion Blur}} &
            \includegraphics[width=0.14\textwidth]{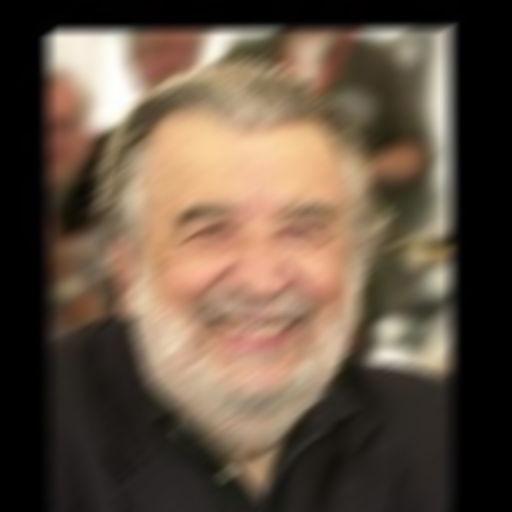} &
            \includegraphics[width=0.14\textwidth]{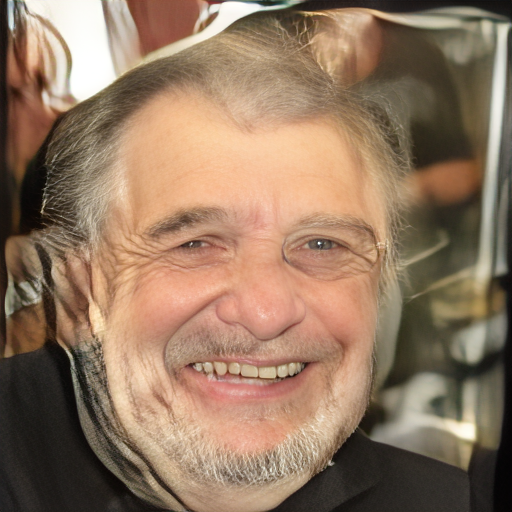} &
            \includegraphics[width=0.14\textwidth]{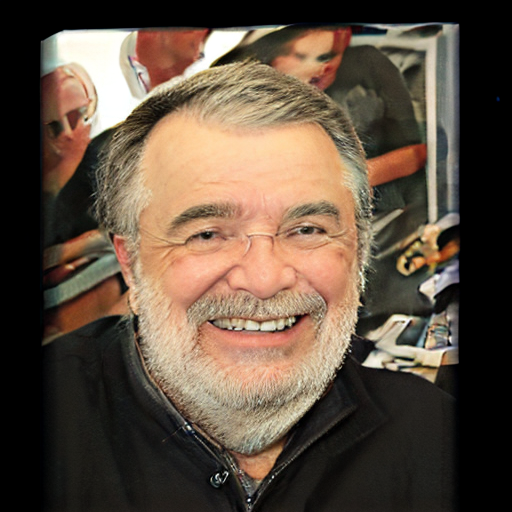} &
            \includegraphics[width=0.14\textwidth]{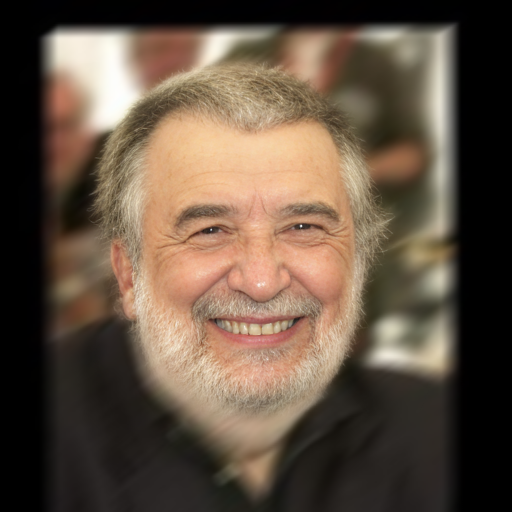} &
            \includegraphics[width=0.14\textwidth]{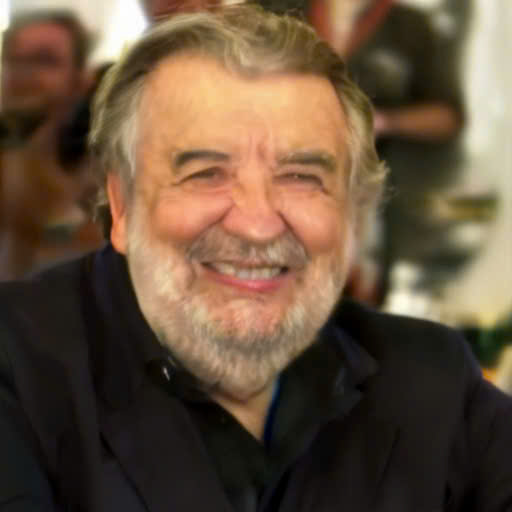} &
            \includegraphics[width=0.14\textwidth]{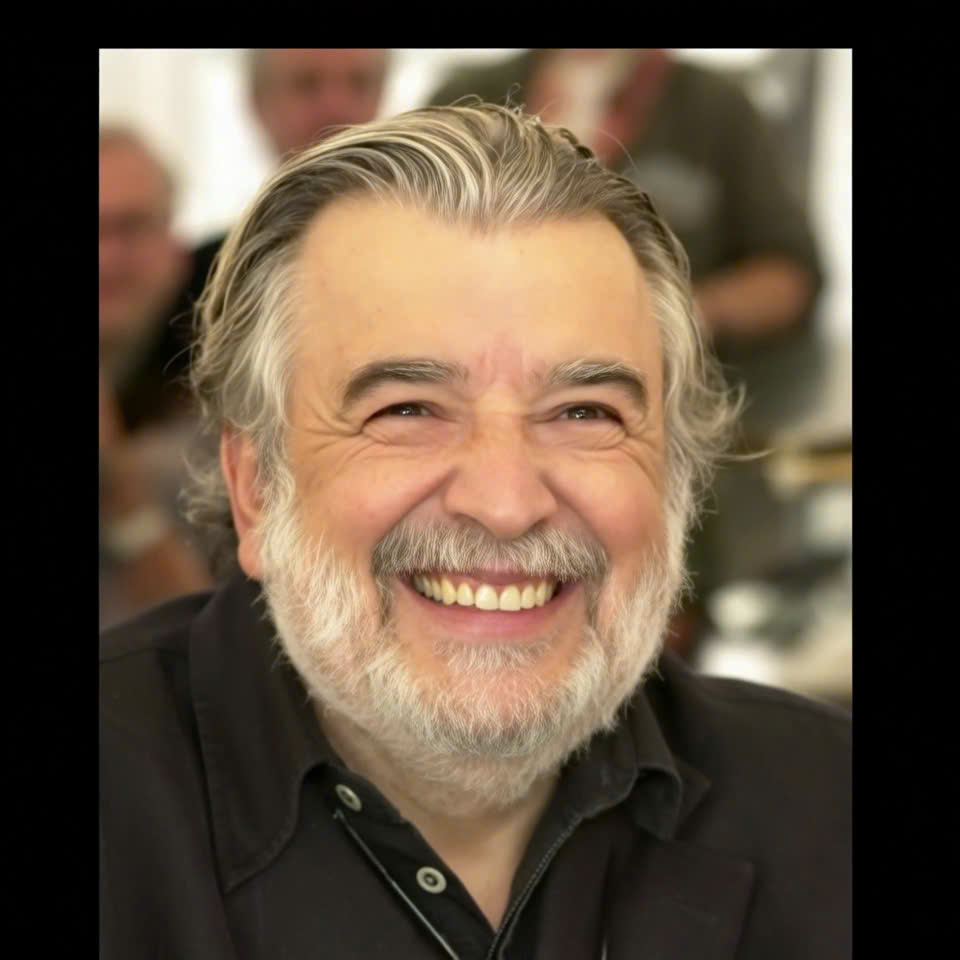} \\[-1pt]
            \rotatebox{90}{\scriptsize \textbf{Gaussian Blur}} &
            \includegraphics[width=0.14\textwidth]{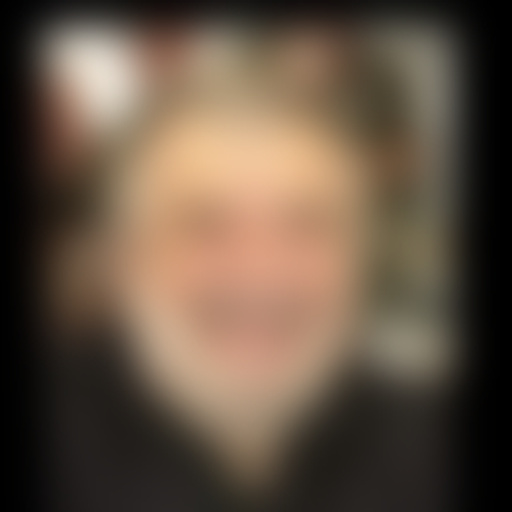} &
            \includegraphics[width=0.14\textwidth]{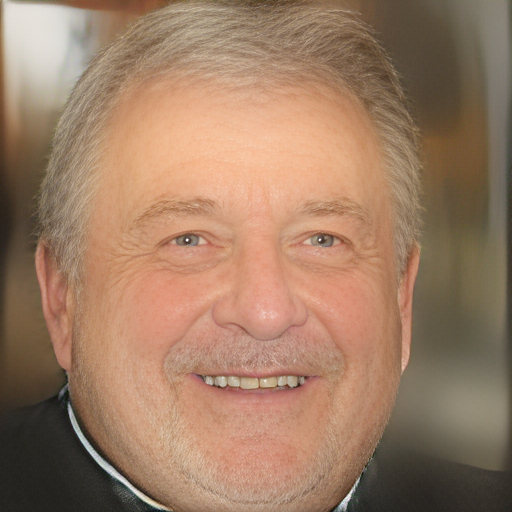} &
            \includegraphics[width=0.14\textwidth]{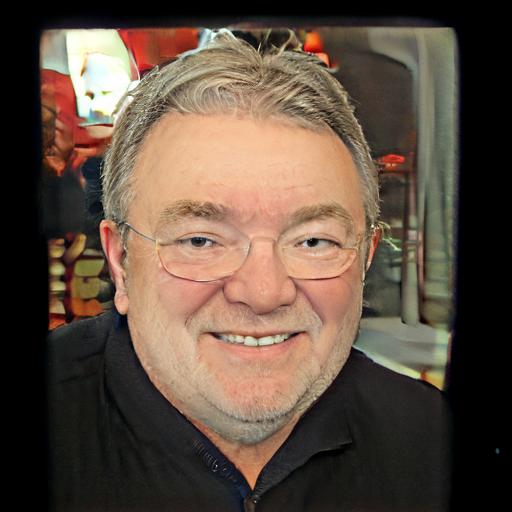} &
            \includegraphics[width=0.14\textwidth]{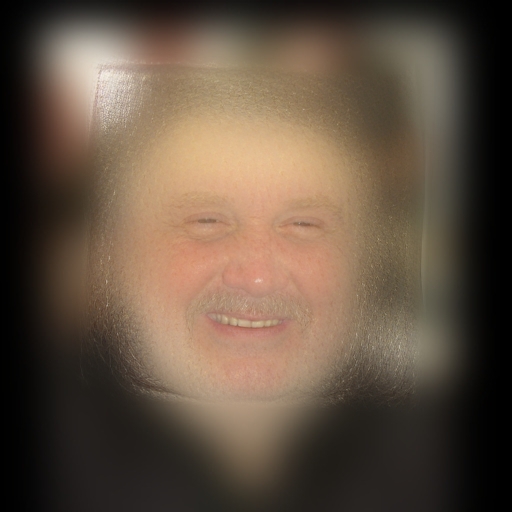} &
            \includegraphics[width=0.14\textwidth]{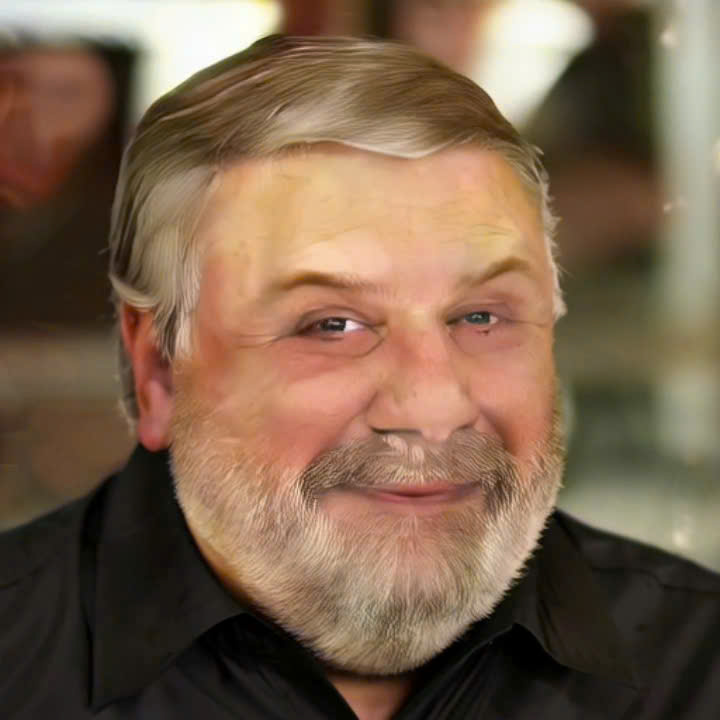} &
            \includegraphics[width=0.14\textwidth]{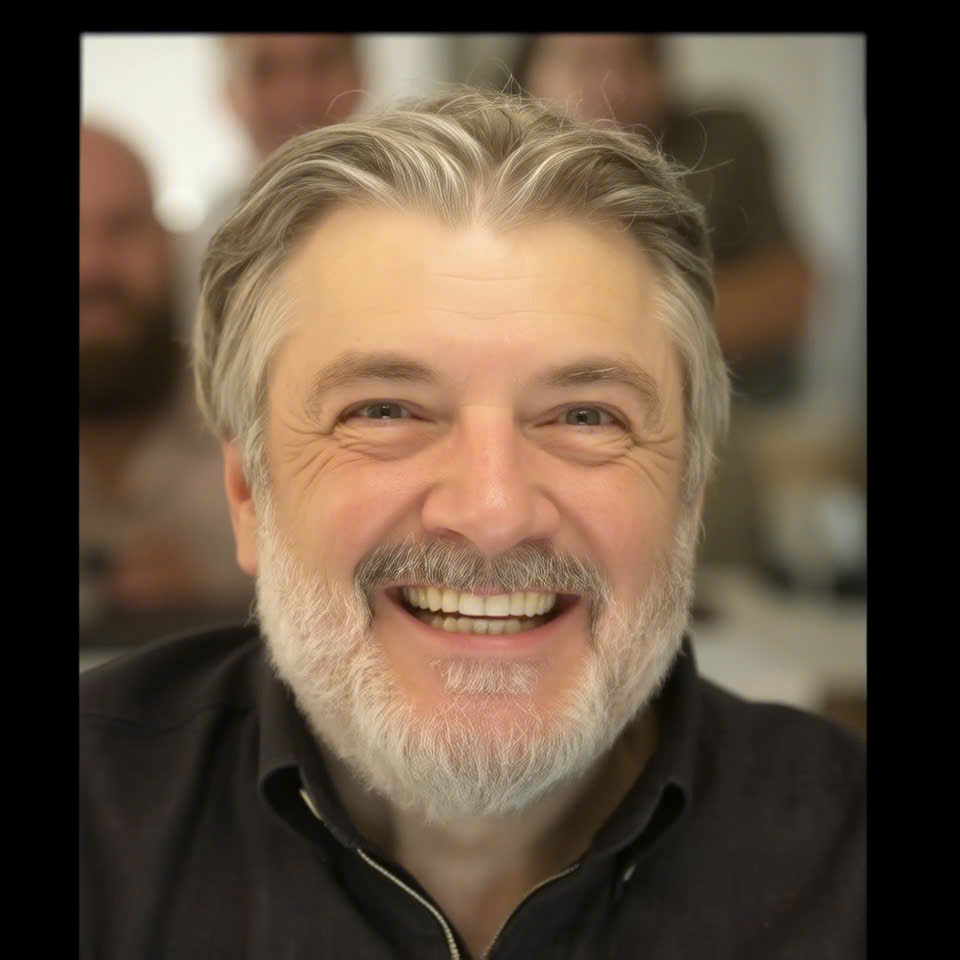} \\[-1pt]
            \rotatebox{90}{\scriptsize \textbf{Low-light}} &
            \includegraphics[width=0.14\textwidth]{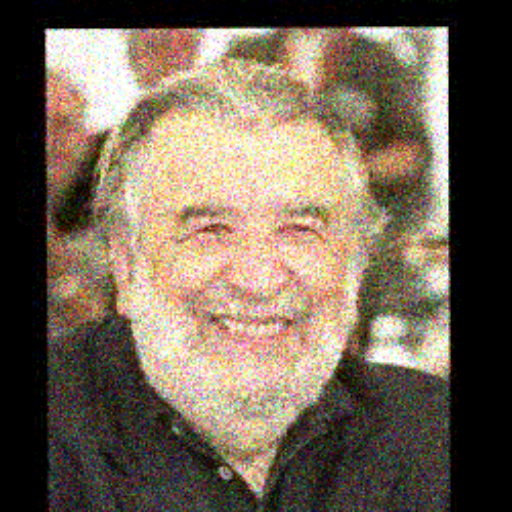} &
            \includegraphics[width=0.14\textwidth]{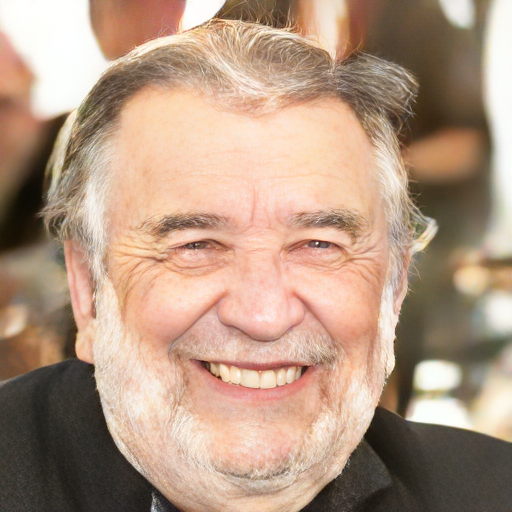} &
            \includegraphics[width=0.14\textwidth]{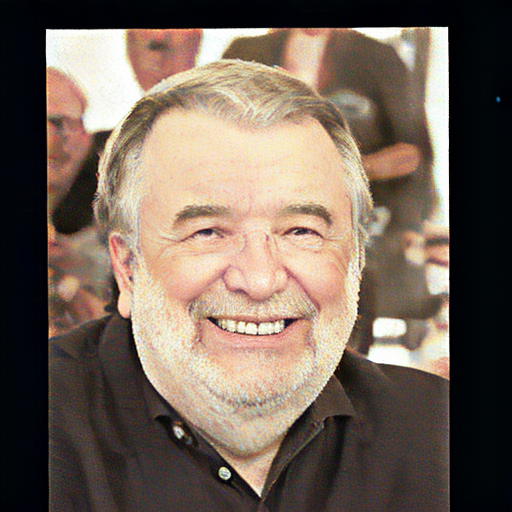} &
            \includegraphics[width=0.14\textwidth]{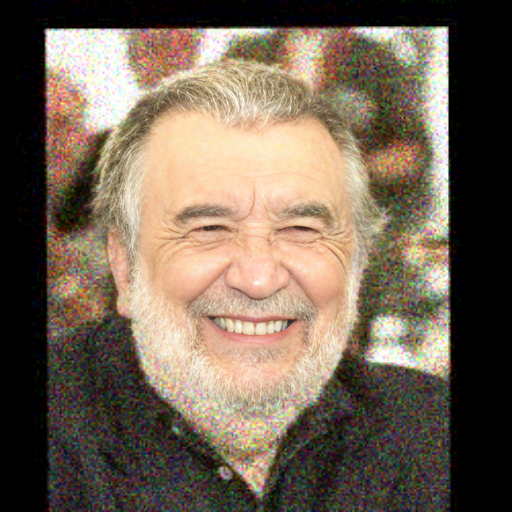} &
            \includegraphics[width=0.14\textwidth]{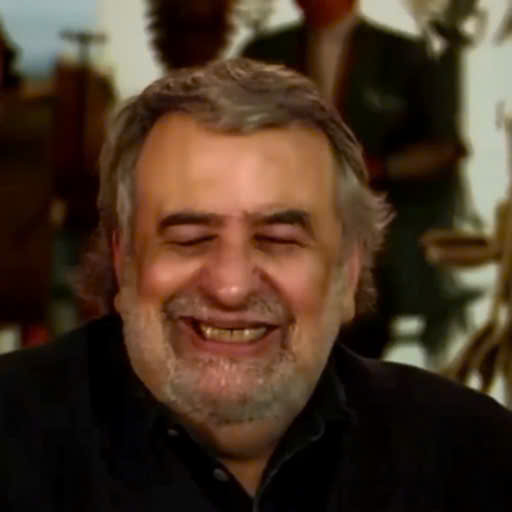} &
            \includegraphics[width=0.14\textwidth]{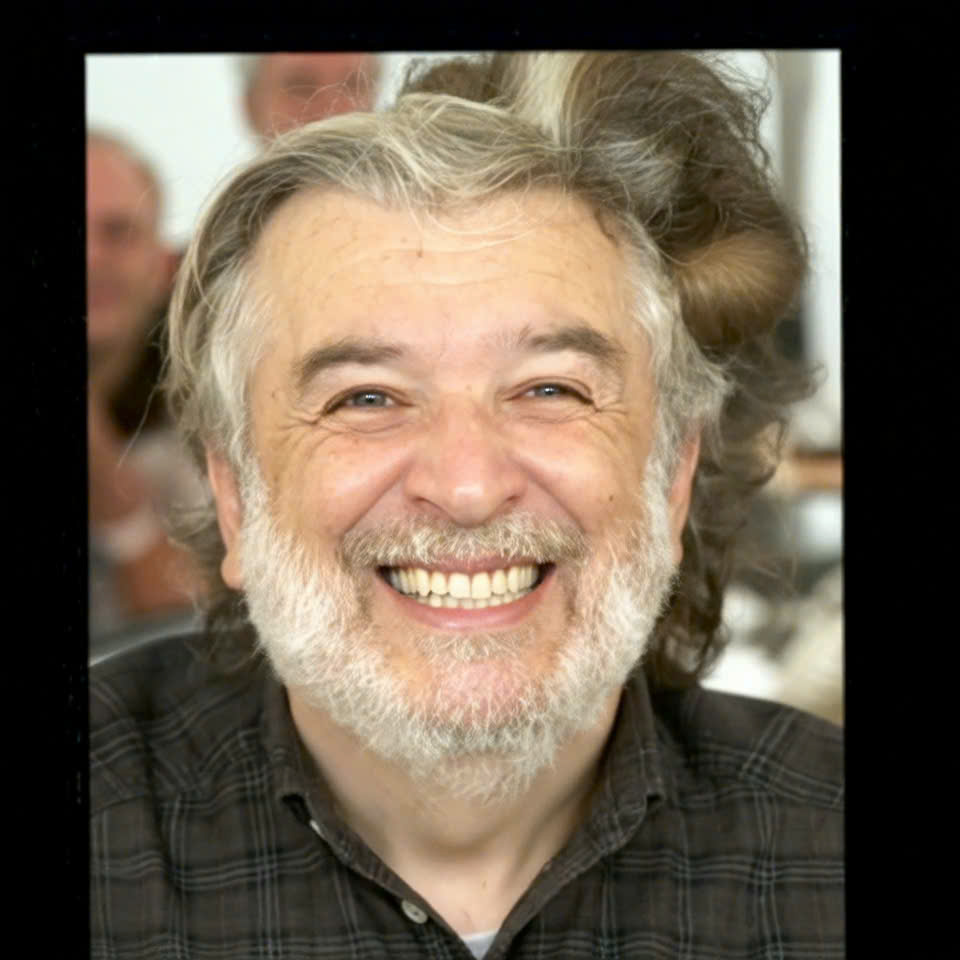} \\[-1pt]
            \rotatebox{90}{\scriptsize \textbf{Down-up Scale}} &
            \includegraphics[width=0.14\textwidth]{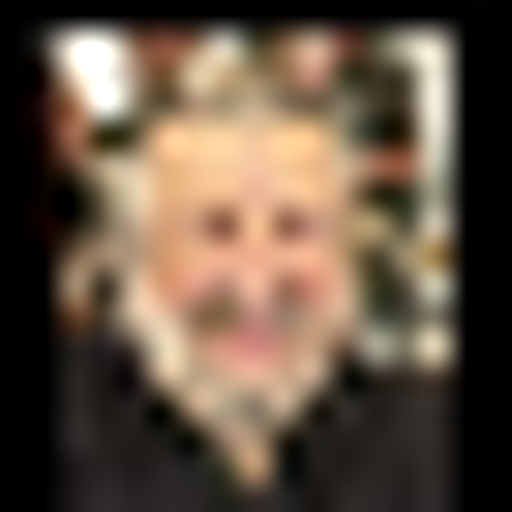} &
            \includegraphics[width=0.14\textwidth]{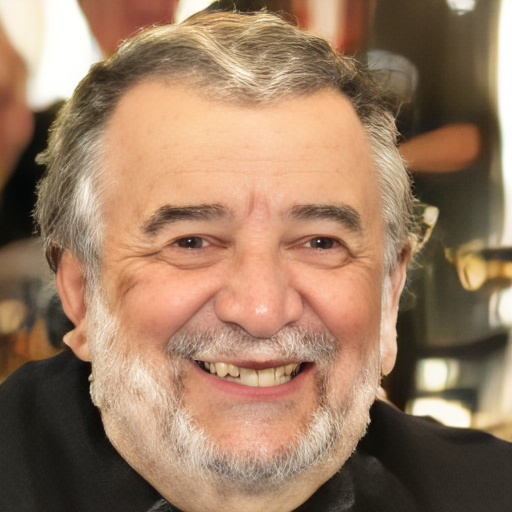} &
            \includegraphics[width=0.14\textwidth]{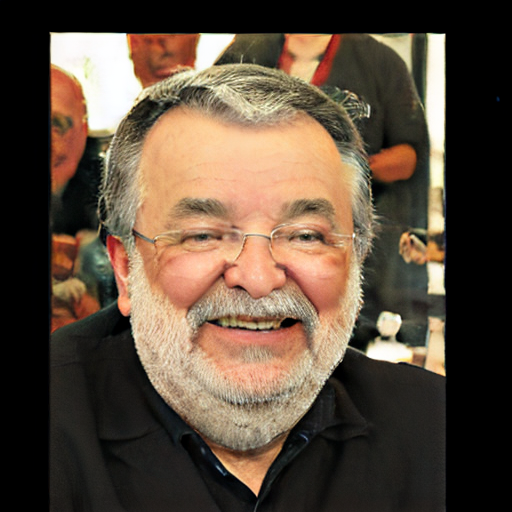} &
            \includegraphics[width=0.14\textwidth]{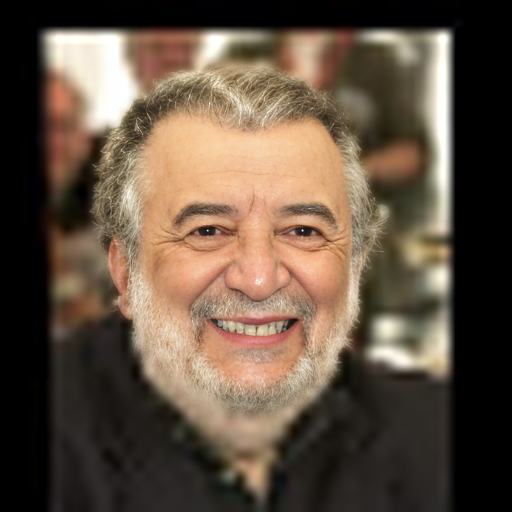} &
            \includegraphics[width=0.14\textwidth]{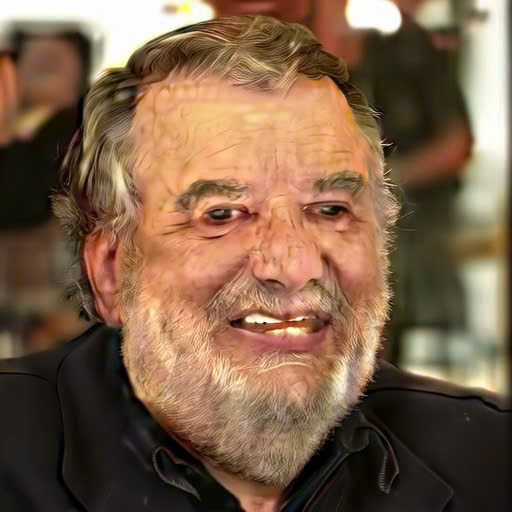} &
            \includegraphics[width=0.14\textwidth]{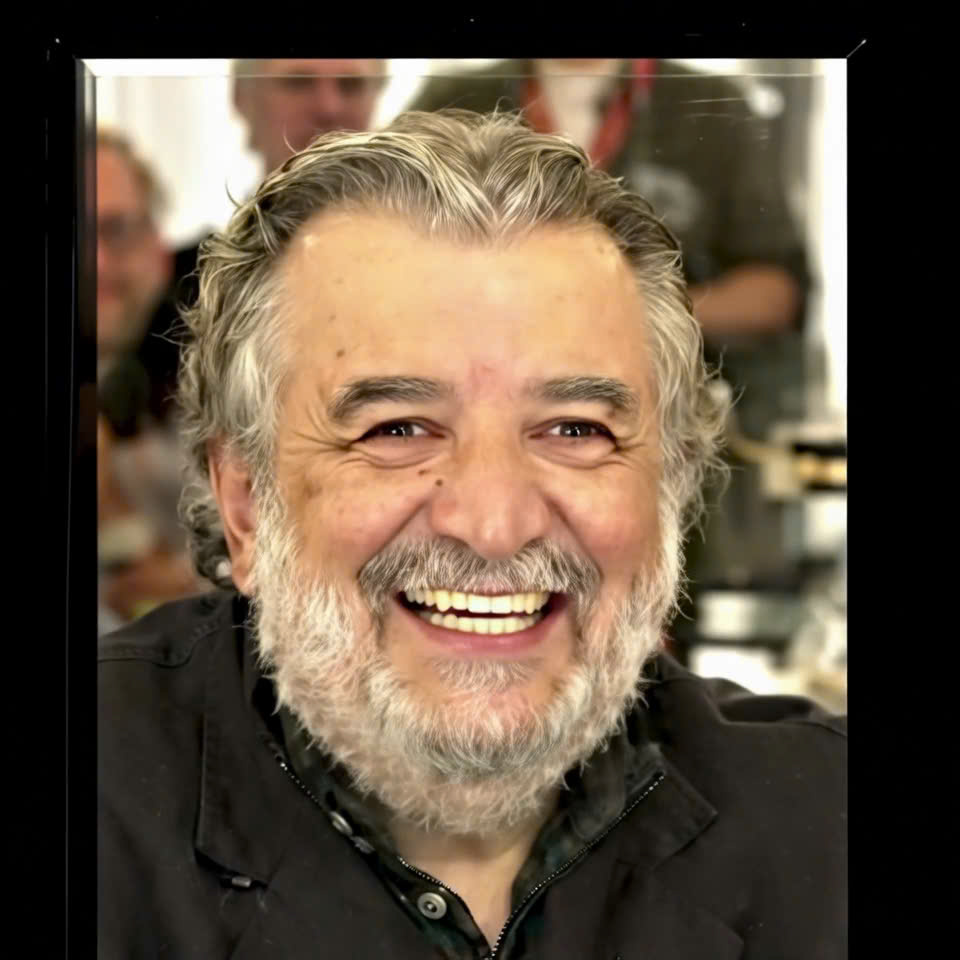} \\[-1pt]
            \rotatebox{90}{\scriptsize \textbf{Salt \& Pepper}} &
            \includegraphics[width=0.14\textwidth]{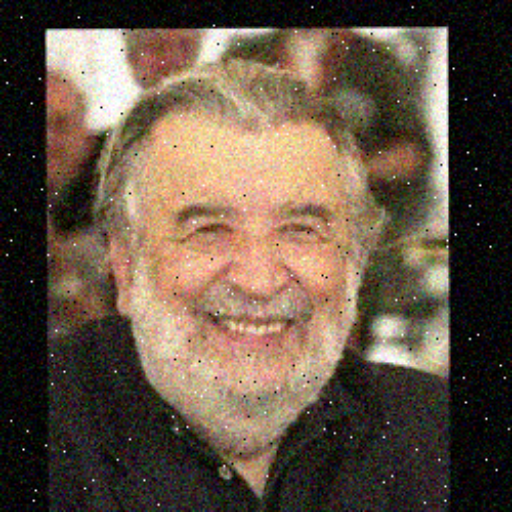} &
            \includegraphics[width=0.14\textwidth]{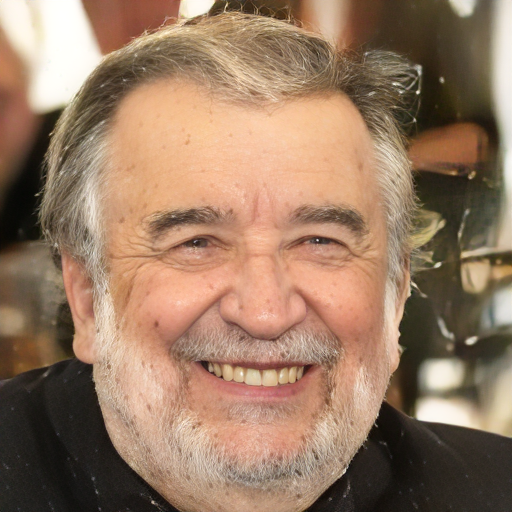} &
            \includegraphics[width=0.14\textwidth]{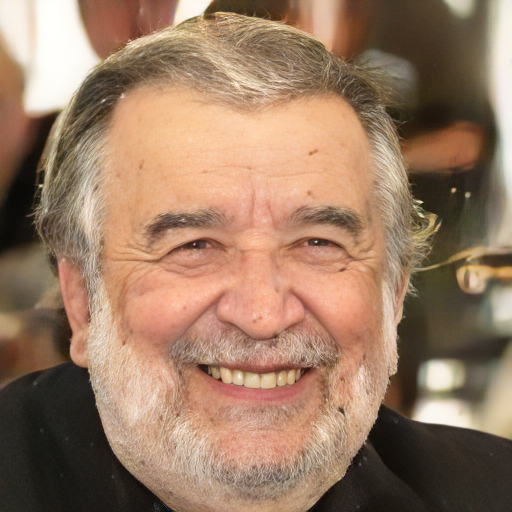} &
            \includegraphics[width=0.14\textwidth]{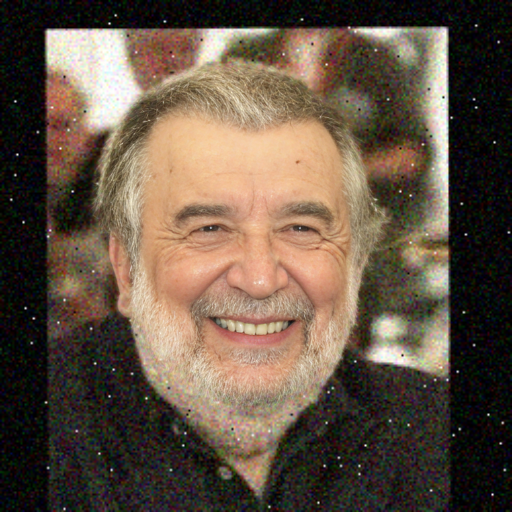} &
            \includegraphics[width=0.14\textwidth]{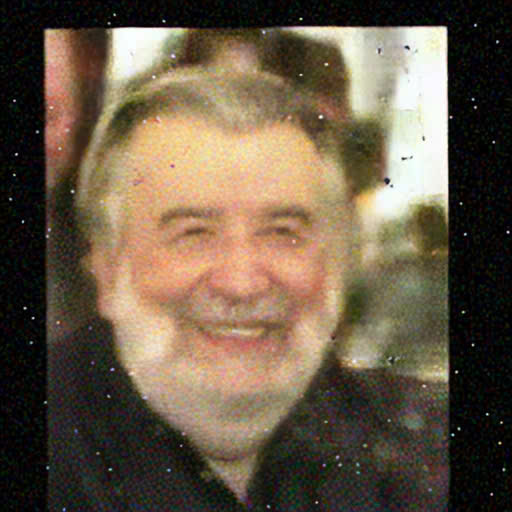} &
            \includegraphics[width=0.14\textwidth]{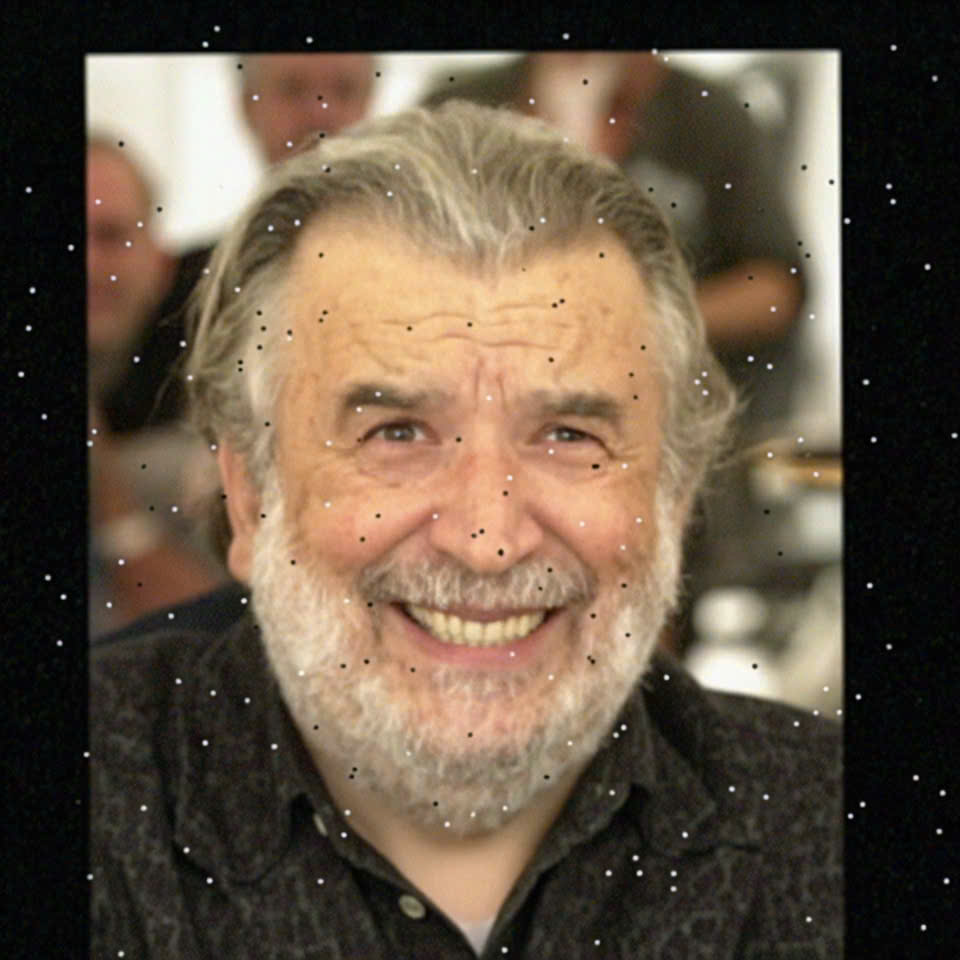} \\
        \end{tabular}
    \end{tabular}}
    \vspace{2mm}
    \caption{Representative outputs under the frontal input protocol. The left panel shows the independent clean reference used for verification together with the clean source image. The right panel shows the degraded input and the output of each evaluated pipeline across the five degradation families. Visual plausibility and verification compatibility are distinct properties, and the panels should be read as illustrations of output character rather than as evidence of identity correctness}\label{fig:frontal_comparison}
\end{figure*}

We take the frontal protocol first, since it is here that all five systems attempt the same task. The prompt preserves the input pose and restricts movement to subtle expression, so any difference reflects what each system does with the degraded observation rather than what it does to the pose. Figure \ref{fig:frontal_comparison} gives a visual impression before we turn to the numbers.

\begin{table*}[htbp]
\centering
\caption{Area under the receiver operating characteristic curve under ArcFace, computed over all 62{,}250 cross-identity impostor pairs and 250 genuine pairs in every cell, with 95 per cent bootstrap half-widths. Wan columns report the fixed frame, so that every pipeline contributes one candidate per input. In the frontal panel, bold marks the highest point estimate among the five evaluated pipelines and excludes the clean-source and unprocessed columns. No value is marked in the side-profile panel, where the Wan columns report pose-canonicalised generation while the restoration columns report same-pose restoration}
\label{tab:auc_arcface}
\small
\renewcommand{\arraystretch}{1.08}
\setlength{\tabcolsep}{3.5pt}
\begin{adjustbox}{max width=\textwidth,center}
\begin{tabular}{llccccccc}
\toprule
\textbf{Degradation} & \textbf{Level} & \textbf{Clean source} & \textbf{Unprocessed} & \textbf{GFPGAN} & \textbf{OSDFace} & \textbf{CodeFormer} & \textbf{Wan 2.1} & \textbf{Wan 2.2} \\
\midrule
\multicolumn{9}{c}{\textit{Frontal input protocol}}\\
\midrule
\multirow{3}{*}{Motion Blur} & L1 & \fpm{1.000}{0.000} & \fpm{1.000}{0.000} & \fpm{0.999}{0.001} & \fpm{0.999}{0.001} & \fpm{0.999}{0.001} & \fpm{0.995}{0.005} & \bfpm{0.999}{0.001} \\
 & L2 & \fpm{1.000}{0.000} & \fpm{0.946}{0.022} & \fpm{0.973}{0.008} & \bfpm{0.978}{0.009} & \fpm{0.962}{0.011} & \fpm{0.961}{0.015} & \fpm{0.973}{0.010} \\
 & L3 & \fpm{1.000}{0.000} & \fpm{0.507}{0.005} & \fpm{0.800}{0.028} & \fpm{0.848}{0.027} & \fpm{0.774}{0.032} & \fpm{0.818}{0.030} & \bfpm{0.858}{0.025} \\
\midrule
\multirow{3}{*}{Down-Up Scaling} & L1 & \fpm{1.000}{0.000} & \fpm{1.000}{0.000} & \fpm{0.997}{0.003} & \fpm{0.999}{0.001} & \bfpm{0.999}{0.001} & \fpm{0.988}{0.009} & \fpm{0.998}{0.002} \\
 & L2 & \fpm{1.000}{0.000} & \fpm{0.976}{0.015} & \fpm{0.969}{0.012} & \bfpm{0.979}{0.008} & \fpm{0.971}{0.013} & \fpm{0.922}{0.020} & \fpm{0.971}{0.009} \\
 & L3 & \fpm{1.000}{0.000} & \fpm{0.656}{0.031} & \fpm{0.807}{0.027} & \fpm{0.838}{0.028} & \fpm{0.768}{0.029} & \fpm{0.718}{0.032} & \bfpm{0.843}{0.026} \\
\midrule
\multirow{3}{*}{Low-Light} & L1 & \fpm{1.000}{0.000} & \fpm{0.971}{0.019} & \fpm{1.000}{0.000} & \bfpm{1.000}{0.000} & \fpm{0.999}{0.001} & \fpm{0.974}{0.014} & \fpm{0.988}{0.010} \\
 & L2 & \fpm{1.000}{0.000} & \fpm{0.500}{0.000} & \fpm{0.939}{0.022} & \bfpm{0.959}{0.012} & \fpm{0.940}{0.022} & \fpm{0.838}{0.030} & \fpm{0.742}{0.038} \\
 & L3 & \fpm{1.000}{0.000} & \fpm{0.500}{0.000} & \fpm{0.545}{0.016} & \bfpm{0.838}{0.026} & \fpm{0.560}{0.019} & \fpm{0.628}{0.035} & \fpm{0.564}{0.037} \\
\midrule
\multirow{3}{*}{Gaussian Blur} & L1 & \fpm{1.000}{0.000} & \fpm{0.569}{0.019} & \fpm{0.746}{0.031} & \fpm{0.770}{0.030} & \fpm{0.601}{0.027} & \fpm{0.733}{0.033} & \bfpm{0.795}{0.032} \\
 & L2 & \fpm{1.000}{0.000} & \fpm{0.505}{0.004} & \fpm{0.658}{0.034} & \fpm{0.687}{0.033} & \fpm{0.508}{0.007} & \fpm{0.636}{0.036} & \bfpm{0.710}{0.034} \\
 & L3 & \fpm{1.000}{0.000} & \fpm{0.500}{0.001} & \fpm{0.561}{0.033} & \fpm{0.600}{0.038} & \fpm{0.500}{0.001} & \fpm{0.559}{0.036} & \bfpm{0.630}{0.034} \\
\midrule
\multirow{3}{*}{Salt \& Pepper} & L1 & \fpm{1.000}{0.000} & \fpm{1.000}{0.000} & \fpm{1.000}{0.000} & \fpm{0.999}{0.001} & \bfpm{1.000}{0.000} & \fpm{0.993}{0.007} & \fpm{0.992}{0.009} \\
 & L2 & \fpm{1.000}{0.000} & \fpm{0.999}{0.001} & \fpm{1.000}{0.000} & \fpm{0.999}{0.001} & \bfpm{1.000}{0.000} & \fpm{0.997}{0.002} & \fpm{0.993}{0.008} \\
 & L3 & \fpm{1.000}{0.000} & \fpm{0.990}{0.011} & \bfpm{1.000}{0.000} & \fpm{0.999}{0.000} & \fpm{0.999}{0.001} & \fpm{0.981}{0.015} & \fpm{0.992}{0.008} \\
\midrule
\multicolumn{9}{c}{\textit{Side-profile input protocol}}\\
\midrule
\multirow{3}{*}{Motion Blur} & L1 & \fpm{1.000}{0.000} & \fpm{0.997}{0.004} & \fpm{0.992}{0.008} & \fpm{0.999}{0.001} & \fpm{0.998}{0.001} & \fpm{0.988}{0.008} & \fpm{0.991}{0.009} \\
 & L2 & \fpm{1.000}{0.000} & \fpm{0.913}{0.027} & \fpm{0.925}{0.021} & \fpm{0.970}{0.012} & \fpm{0.944}{0.018} & \fpm{0.944}{0.018} & \fpm{0.950}{0.016} \\
 & L3 & \fpm{1.000}{0.000} & \fpm{0.524}{0.010} & \fpm{0.772}{0.032} & \fpm{0.847}{0.027} & \fpm{0.753}{0.033} & \fpm{0.810}{0.028} & \fpm{0.838}{0.030} \\
\midrule
\multirow{3}{*}{Down-Up Scaling} & L1 & \fpm{1.000}{0.000} & \fpm{0.999}{0.001} & \fpm{0.985}{0.011} & \fpm{0.999}{0.001} & \fpm{0.995}{0.005} & \fpm{0.971}{0.013} & \fpm{0.994}{0.004} \\
 & L2 & \fpm{1.000}{0.000} & \fpm{0.950}{0.022} & \fpm{0.944}{0.018} & \fpm{0.978}{0.008} & \fpm{0.961}{0.012} & \fpm{0.895}{0.024} & \fpm{0.953}{0.016} \\
 & L3 & \fpm{1.000}{0.000} & \fpm{0.674}{0.033} & \fpm{0.804}{0.031} & \fpm{0.867}{0.026} & \fpm{0.797}{0.030} & \fpm{0.723}{0.033} & \fpm{0.833}{0.026} \\
\midrule
\multirow{3}{*}{Low-Light} & L1 & \fpm{1.000}{0.000} & \fpm{0.949}{0.026} & \fpm{0.993}{0.006} & \fpm{0.998}{0.001} & \fpm{0.998}{0.002} & \fpm{0.952}{0.021} & \fpm{0.950}{0.020} \\
 & L2 & \fpm{1.000}{0.000} & \fpm{0.500}{0.000} & \fpm{0.911}{0.023} & \fpm{0.961}{0.015} & \fpm{0.896}{0.027} & \fpm{0.820}{0.030} & \fpm{0.677}{0.035} \\
 & L3 & \fpm{1.000}{0.000} & \fpm{0.500}{0.000} & \fpm{0.513}{0.007} & \fpm{0.860}{0.024} & \fpm{0.527}{0.011} & \fpm{0.615}{0.035} & \fpm{0.548}{0.036} \\
\midrule
\multirow{3}{*}{Gaussian Blur} & L1 & \fpm{1.000}{0.000} & \fpm{0.555}{0.019} & \fpm{0.677}{0.033} & \fpm{0.802}{0.028} & \fpm{0.600}{0.026} & \fpm{0.716}{0.034} & \fpm{0.795}{0.031} \\
 & L2 & \fpm{1.000}{0.000} & \fpm{0.504}{0.004} & \fpm{0.600}{0.037} & \fpm{0.697}{0.033} & \fpm{0.513}{0.009} & \fpm{0.629}{0.036} & \fpm{0.722}{0.035} \\
 & L3 & \fpm{1.000}{0.000} & \fpm{0.500}{0.001} & \fpm{0.568}{0.038} & \fpm{0.625}{0.033} & \fpm{0.500}{0.001} & \fpm{0.568}{0.035} & \fpm{0.628}{0.034} \\
\midrule
\multirow{3}{*}{Salt \& Pepper} & L1 & \fpm{1.000}{0.000} & \fpm{0.972}{0.019} & \fpm{0.996}{0.005} & \fpm{0.999}{0.001} & \fpm{1.000}{0.000} & \fpm{0.988}{0.008} & \fpm{1.000}{0.000} \\
 & L2 & \fpm{1.000}{0.000} & \fpm{0.951}{0.025} & \fpm{0.993}{0.008} & \fpm{0.999}{0.001} & \fpm{0.998}{0.002} & \fpm{0.983}{0.011} & \fpm{0.999}{0.000} \\
 & L3 & \fpm{1.000}{0.000} & \fpm{0.904}{0.034} & \fpm{0.988}{0.011} & \fpm{0.999}{0.001} & \fpm{0.996}{0.005} & \fpm{0.977}{0.015} & \fpm{0.995}{0.005} \\
\botrule
\end{tabular}%
\end{adjustbox}
\end{table*}

The upper panel of Table \ref{tab:auc_arcface} reports the frontal results. The first observation is that image-to-video generation does not hold a general advantage once each pipeline is allowed one candidate. Excluding salt-and-pepper noise, where the restoration inputs differed and which is therefore left out of all counts, Wan 2.1 exceeds OSDFace in none of the twelve frontal cells under ArcFace and Wan 2.2 in five, with mean differences of $-0.061$ and $-0.036$. Across all forty-eight matched cells spanning both protocols and both backbones, Wan 2.1 leads in three and Wan 2.2 in eleven. OSDFace is the stronger pipeline overall.

What remains is specific rather than general. Low light is a decisive win for restoration, OSDFace reaching 0.838 at the severest frontal level against 0.628 for the best Wan pipeline, a separation far larger than any interval in the table. Gaussian blur runs the other way, Wan 2.2 holding the highest estimate at all three frontal severities with 0.795, 0.710 and 0.630 against 0.770, 0.687 and 0.600 for OSDFace. Severe motion blur is close enough to be called even, Wan 2.2 reaching 0.858 against 0.848, a difference well inside the half-widths of 0.025 and 0.027. Down-up scaling gives 0.843 against 0.838 at the severest level, which is likewise a tie, and salt-and-pepper noise leaves every pipeline above 0.99 and discriminates nothing.

\begin{table*}[htbp]
\centering
\caption{True accept rate at a false accept rate of one per cent under ArcFace. Failures to produce an embedding are counted as non-matches, so the rates describe end-to-end pipeline performance over all 250 genuine attempts. Wan columns report the fixed frame. Bold marks the highest point estimate among the five evaluated pipelines in the frontal panel only}
\label{tab:tar_arcface}
\small
\renewcommand{\arraystretch}{1.08}
\setlength{\tabcolsep}{3pt}
\begin{adjustbox}{max width=\textwidth,center}
\begin{tabular}{llccccccc}
\toprule
\textbf{Degradation} & \textbf{Level} & \textbf{Clean source} & \textbf{Unprocessed} & \textbf{GFPGAN} & \textbf{OSDFace} & \textbf{CodeFormer} & \textbf{Wan 2.1} & \textbf{Wan 2.2} \\
\midrule
\multicolumn{9}{c}{\textit{Frontal input protocol}}\\
\midrule
\multirow{3}{*}{Motion Blur} & L1 & 0.996 & 0.996 & 0.992 & 0.988 & \textbf{0.992} & 0.952 & 0.972 \\
 & L2 & 0.996 & 0.724 & 0.680 & 0.748 & 0.688 & 0.756 & \textbf{0.756} \\
 & L3 & 0.996 & 0.076 & 0.164 & 0.288 & 0.196 & 0.272 & \textbf{0.324} \\
\midrule
\multirow{3}{*}{Down-Up Scaling} & L1 & 0.996 & 0.988 & 0.968 & 0.976 & \textbf{0.976} & 0.904 & 0.972 \\
 & L2 & 0.996 & 0.852 & 0.772 & 0.776 & \textbf{0.780} & 0.548 & 0.720 \\
 & L3 & 0.996 & 0.208 & 0.200 & \textbf{0.300} & 0.172 & 0.128 & 0.292 \\
\midrule
\multirow{3}{*}{Low-Light} & L1 & 0.996 & 0.956 & \textbf{0.996} & 0.992 & 0.984 & 0.872 & 0.948 \\
 & L2 & 0.996 & 0.008 & \textbf{0.724} & 0.660 & 0.704 & 0.328 & 0.268 \\
 & L3 & 0.996 & 0.000 & 0.084 & \textbf{0.284} & 0.188 & 0.056 & 0.036 \\
\midrule
\multirow{3}{*}{Gaussian Blur} & L1 & 0.996 & 0.088 & 0.064 & 0.148 & 0.032 & 0.116 & \textbf{0.192} \\
 & L2 & 0.996 & 0.036 & 0.016 & 0.076 & 0.024 & 0.076 & \textbf{0.088} \\
 & L3 & 0.996 & 0.012 & 0.008 & 0.032 & 0.008 & 0.036 & \textbf{0.060} \\
\midrule
\multirow{3}{*}{Salt \& Pepper} & L1 & 0.996 & 0.992 & 0.992 & 0.988 & \textbf{0.992} & 0.972 & 0.976 \\
 & L2 & 0.996 & 0.992 & \textbf{0.996} & 0.992 & 0.988 & 0.964 & 0.980 \\
 & L3 & 0.996 & 0.980 & \textbf{0.996} & 0.992 & 0.980 & 0.924 & 0.976 \\
\midrule
\multicolumn{9}{c}{\textit{Side-profile input protocol}}\\
\midrule
\multirow{3}{*}{Motion Blur} & L1 & 1.000 & 0.976 & 0.964 & 0.980 & 0.968 & 0.940 & 0.940 \\
 & L2 & 1.000 & 0.692 & 0.596 & 0.708 & 0.668 & 0.660 & 0.656 \\
 & L3 & 1.000 & 0.092 & 0.212 & 0.268 & 0.160 & 0.244 & 0.292 \\
\midrule
\multirow{3}{*}{Down-Up Scaling} & L1 & 1.000 & 0.980 & 0.940 & 0.988 & 0.944 & 0.808 & 0.920 \\
 & L2 & 1.000 & 0.816 & 0.680 & 0.800 & 0.676 & 0.464 & 0.652 \\
 & L3 & 1.000 & 0.324 & 0.240 & 0.356 & 0.228 & 0.120 & 0.248 \\
\midrule
\multirow{3}{*}{Low-Light} & L1 & 1.000 & 0.924 & 0.976 & 0.960 & 0.988 & 0.804 & 0.832 \\
 & L2 & 1.000 & 0.008 & 0.596 & 0.712 & 0.592 & 0.296 & 0.132 \\
 & L3 & 1.000 & 0.000 & 0.060 & 0.312 & 0.124 & 0.032 & 0.032 \\
\midrule
\multirow{3}{*}{Gaussian Blur} & L1 & 1.000 & 0.088 & 0.096 & 0.196 & 0.048 & 0.132 & 0.228 \\
 & L2 & 1.000 & 0.020 & 0.056 & 0.096 & 0.032 & 0.064 & 0.116 \\
 & L3 & 1.000 & 0.024 & 0.040 & 0.044 & 0.012 & 0.040 & 0.044 \\
\midrule
\multirow{3}{*}{Salt \& Pepper} & L1 & 1.000 & 0.964 & 0.984 & 0.976 & 0.996 & 0.880 & 0.980 \\
 & L2 & 1.000 & 0.932 & 0.980 & 0.972 & 0.992 & 0.884 & 0.984 \\
 & L3 & 1.000 & 0.868 & 0.968 & 0.964 & 0.980 & 0.860 & 0.976 \\
\botrule
\end{tabular}%
\end{adjustbox}
\end{table*}

Table \ref{tab:tar_arcface} shows the same structure at a controlled operating point. The pattern of Table \ref{tab:auc_arcface} survives, but the absolute values make the practical position clearer. At the severest motion blur a true accept rate of 0.324 for the best pipeline means that roughly two attempts in three fail at a false accept rate of one per cent, and under severe low light and Gaussian blur the best figures are 0.284 and 0.060. Whatever the ordering between pipelines, none of them restores usable verification performance once degradation is severe.

\subsection{What frame selection contributes}\label{sec:res-selection}

A generated sequence offers eighteen candidate images, and an evaluator is free to score the one on which the detector is most confident. That is the natural choice, and it is what a deployed system would do. It is nonetheless a different operation from generating a good image, because it draws on a maximum over many attempts rather than on the quality of any one of them. Scoring a fixed temporal position alongside the confidence-selected frame allows the two contributions to be separated.

The effect is substantial and it runs in one direction. Under ArcFace on frontal input, moving from confidence-selected to fixed-frame scoring lowers Wan 2.1 in all fifteen cells and Wan 2.2 in twelve, by 0.045 and 0.026 on average. Under the side-profile protocol it lowers Wan 2.2 in all fifteen cells under both backbones. The consequence for the headline comparison is that the margin of the best Wan pipeline over OSDFace under severe frontal motion blur falls from 0.112 to 0.029, so roughly three-quarters of the apparent advantage of generation in that cell is attributable to having eighteen candidates rather than one.

Random selection from the central region sits between the two, which indicates that the benefit comes from the maximum rather than from the choice of position. Under severe frontal motion blur the fixed frame reaches 0.858 against 0.830 for a random draw. The size of the selection effect also depends on the recognition backbone, since no systematic reduction appears on frontal input under FaceNet512. Selection is therefore not a neutral implementation detail, and a comparison that leaves it uncontrolled will attribute to architecture what belongs to repetition.

\subsection{Processing under mild corruption}\label{sec:res-mild}

A pattern visible across the whole table is easily missed when it is read family by family, and it concerns whether applying any pipeline is worthwhile. Counting every comparison between a pipeline and the unprocessed image, the pipeline returns the lower area under the curve in a substantial minority of cells, and the concentration is strongly uneven across severity.

Because the unprocessed image fails detection far more often than any pipeline, a naive count would flatter the baseline by scoring it on an easier subset. We therefore restrict the count to cells in which both the baseline and the pipeline produced an embedding for all 250 identities, so that no detection asymmetry is possible. On that strict basis the pipeline is worse in forty-eight of one hundred and three comparisons at the mildest level, in nine of seventy-seven at the intermediate level and in three of seventy at the severest. The risk of net harm therefore declines monotonically as the corruption being addressed becomes worse.

The individual cells are unambiguous. Under frontal ArcFace at the mildest level, the unprocessed image attains an area under the curve of 1.000 for motion blur, down-up scaling and salt-and-pepper noise, while every pipeline sits at or below it and Wan 2.1 falls to 0.995, 0.988 and 0.993 respectively. The differences are small in each instance, and it is their consistency across families, poses and backbones that makes the pattern worth reporting. Two readings are available and the present design does not distinguish them, since processing may remove genuine identity information along with the corruption, or each pipeline may impose a distributional signature that is harmless when it replaces heavy degradation but detrimental when it replaces an image the embedding could already handle. Either way the practical implication is that processing applied indiscriminately to an input of unknown quality carries a real prospect of making matters worse, which motivates evaluation of a quality-conditional policy although no such policy is assessed here.

\subsection{Identification and false-identity attraction}\label{sec:res-identification}

Verification asks only whether an output is close enough to the correct reference to be accepted. It does not ask whether the output is closer to that reference than to anyone else, and the two questions come apart sharply under degradation.

\begin{table*}[htbp]
\centering
\caption{Identification behaviour at the severest configured level under ArcFace. Rank-1 is closed-set identification against the full gallery of 250 references. The attraction count is the number of identities out of 250 whose output lies closer to some other identity than to its own reference. The clean source attains rank-1 of 0.996 with one attraction case in every condition}
\label{tab:rank1}
\footnotesize
\renewcommand{\arraystretch}{0.95}
\setlength{\tabcolsep}{4pt}
\begin{adjustbox}{max width=\textwidth,center}
\begin{tabular}{llcccccc}
\toprule
\multicolumn{2}{l}{} & \multicolumn{6}{c}{\textbf{Rank-1 identification} \quad / \quad \textbf{attraction count}} \\
\cmidrule(lr){3-8}
\textbf{Pose} & \textbf{Degradation} & \textbf{Unprocessed} & \textbf{GFPGAN} & \textbf{OSDFace} & \textbf{CodeFormer} & \textbf{Wan 2.1} & \textbf{Wan 2.2} \\
\midrule
\multirow{5}{*}{Frontal} & Motion Blur & 0.016 / 246 & 0.096 / 226 & 0.188 / 203 & 0.100 / 225 & 0.168 / 208 & 0.220 / 195 \\
 & Down-Up Scaling & 0.116 / 221 & 0.104 / 224 & 0.204 / 199 & 0.096 / 226 & 0.068 / 233 & 0.180 / 205 \\
 & Low-Light & 0.000 / 250 & 0.036 / 241 & 0.196 / 201 & 0.108 / 223 & 0.020 / 245 & 0.016 / 246 \\
 & Gaussian Blur & 0.004 / 249 & 0.004 / 249 & 0.016 / 246 & 0.000 / 250 & 0.008 / 248 & 0.032 / 242 \\
 & Salt \& Pepper & 0.980 / 5 & 0.972 / 7 & 0.956 / 11 & 0.976 / 6 & 0.892 / 27 & 0.960 / 10 \\
\midrule
\multirow{5}{*}{Side-profile} & Motion Blur & 0.040 / 240 & 0.092 / 227 & 0.160 / 210 & 0.104 / 224 & 0.132 / 217 & 0.192 / 202 \\
 & Down-Up Scaling & 0.212 / 197 & 0.144 / 214 & 0.224 / 194 & 0.132 / 217 & 0.080 / 230 & 0.160 / 210 \\
 & Low-Light & 0.000 / 250 & 0.012 / 247 & 0.192 / 202 & 0.060 / 235 & 0.020 / 245 & 0.016 / 246 \\
 & Gaussian Blur & 0.000 / 250 & 0.016 / 246 & 0.012 / 247 & 0.004 / 249 & 0.016 / 246 & 0.016 / 246 \\
 & Salt \& Pepper & 0.864 / 34 & 0.948 / 13 & 0.920 / 20 & 0.960 / 10 & 0.768 / 58 & 0.928 / 18 \\
\botrule
\end{tabular}%
\end{adjustbox}
\end{table*}

Table \ref{tab:rank1} reports closed-set identification against the full gallery of 250 references at the severest configured level, together with the number of identities whose output lies nearer to some other identity than to its own reference. The clean source attains rank-1 of 0.996 with a single attraction case. Every pipeline collapses. Under frontal motion blur the best rank-1 is 0.220 for Wan 2.2 and the best attraction count is 195 of 250, so for more than three-quarters of identities the processed output resembles the wrong person more than the right one. The mean genuine-to-nearest-impostor margin turns negative for every pipeline in these cells.

The effect is not confined to severe degradation, and at mild levels it runs against the pipelines in a way the verification tables do not reveal. Under frontal down-up scaling at the mildest level the unprocessed image has six identities closer to a wrong match, while CodeFormer has twelve, GFPGAN fourteen, Wan 2.2 twenty-one and Wan 2.1 forty-two. Processing therefore increases false-identity attraction in precisely the regime where it also reduces verification performance. We draw the obvious conclusion, which is that a high verification score should not be read as evidence that identity has been recovered, and that these outputs are unsuitable as evidence of identity wherever a false association would carry consequences.

\subsection{Pipeline reliability and computational cost}\label{sec:res-reliability}

Two practical properties separate the pipelines more sharply than any verification measure, and both bear on deployment.

The first is reliability. Counting every candidate image across all cells, the unprocessed input fails to yield an embedding in 18.5 per cent of attempts, which is expected, but the pipelines differ among themselves by two orders of magnitude. CodeFormer fails in 8.7 per cent of attempts and GFPGAN in 2.2 per cent, whereas OSDFace fails in 0.11 per cent and the fixed-frame Wan 2.2 output never fails at all. At the severest level the spread widens, with CodeFormer failing in 16.7 per cent of attempts against 0.34 per cent for OSDFace. Since these failures are counted as non-matches throughout, they are already reflected in the reported rates, but they are worth stating separately because a pipeline that frequently returns an image from which no face can be extracted is unusable regardless of how it scores on the remainder. Random frame selection fails fifteen times more often than fixed selection for Wan 2.1, which is a further argument against selection rules that are not fixed in advance.

\begin{table}[htbp]
\centering
\caption{Computational cost measured on a single RTX 4090. Values for the video pipelines refer to the generation of one eighteen-frame sequence at 480p with thirty sampling steps, from which one frame is retained. Configurations are those used for the main experiments rather than matched for output scale}
\label{tab:cost}
\footnotesize
\setlength{\tabcolsep}{4pt}
\begin{tabular}{@{}llccc@{}}
\toprule
Pipeline & Configuration & Median time (s) & Peak VRAM (GB) & Parameters \\
\midrule
GFPGAN     & v1.4, fourfold upscaling      & 0.13 & 1.2  & 87 M \\
CodeFormer & fidelity weight 0.5, no upscaling & 0.39 & 1.5  & 94 M \\
OSDFace    & one step, SD 2.1 base, fp16   & 1.15 & 11.4 & 1.13 B \\
Wan 2.1    & I2V 14B, int8, 30 steps       & 74   & 18   & 14 B \\
Wan 2.2    & I2V 14B, two experts, int8    & 110  & 21   & 14 B \\
\botrule
\end{tabular}
\end{table}

The second is cost. Table \ref{tab:cost} reports median inference time, peak memory and parameter count on a single RTX 4090. Producing one usable frame from a video model costs between sixty-four and eight hundred and forty-six times a restoration pass, depending on which restoration baseline is taken as the comparator, and the video models carry between twelve and one hundred and sixty-one times as many parameters. Peak memory rises from under 2 GB for the two lightweight restoration models to approximately 21 GB for Wan 2.2, which approaches the capacity of the device used here. Set against the verification results, the position is that the one condition in which generation holds a consistent edge, Gaussian blur, is bought at roughly two orders of magnitude in inference cost.

\subsection{Side-profile pose-canonicalised generation}\label{sec:res-side}

\begin{figure*}[htbp]
    \centering
    \setlength{\tabcolsep}{1pt}
    \resizebox{0.97\textwidth}{!}{
    \begin{tabular}{c c}
        \begin{tabular}{c}
            \includegraphics[width=0.18\textwidth]{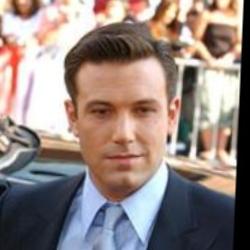} \\
            \textbf{Reference} \\[3mm]
            \includegraphics[width=0.18\textwidth]{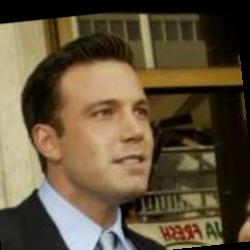} \\
            \textbf{Ground Truth}
        \end{tabular}
        &
        \begin{tabular}{c cccccc}
            & \textbf{Degraded Input} & \textbf{GFPGAN} & \textbf{OSDFace} & \textbf{CodeFormer} & \textbf{Wan 2.1} & \textbf{Wan 2.2} \\
            \\[2pt]
            \rotatebox{90}{\scriptsize \textbf{Motion Blur}} &
            \includegraphics[width=0.14\textwidth]{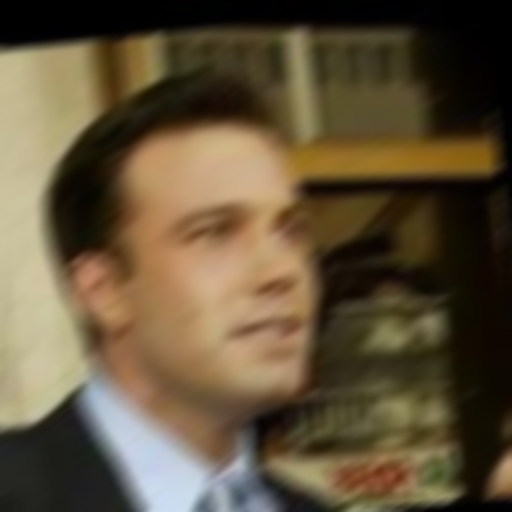} &
            \includegraphics[width=0.14\textwidth]{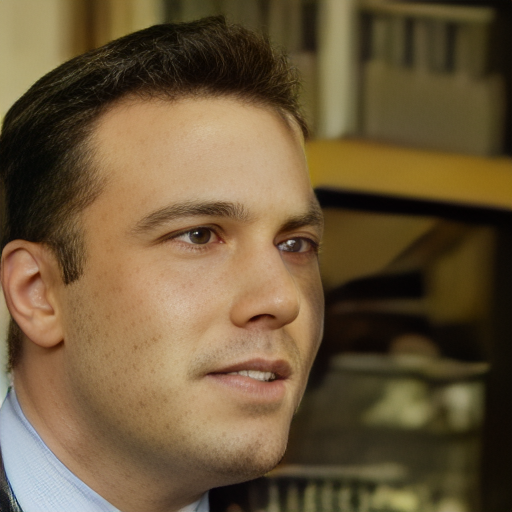} &
            \includegraphics[width=0.14\textwidth]{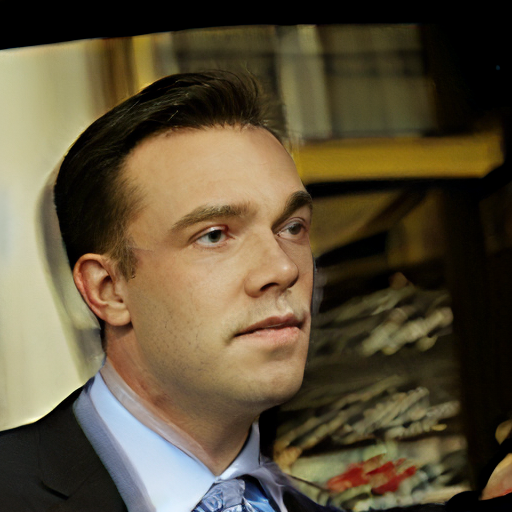} &
            \includegraphics[width=0.14\textwidth]{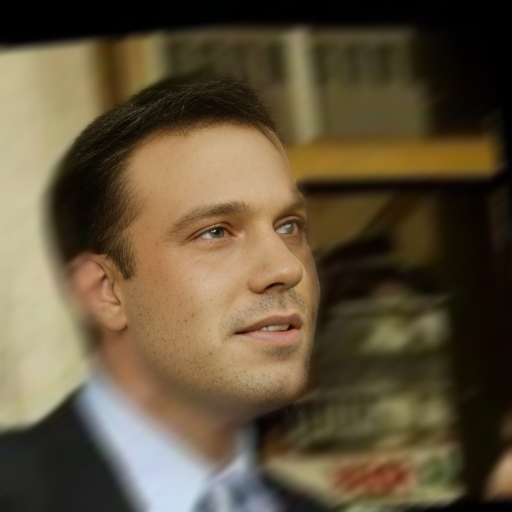} &
            \includegraphics[width=0.14\textwidth]{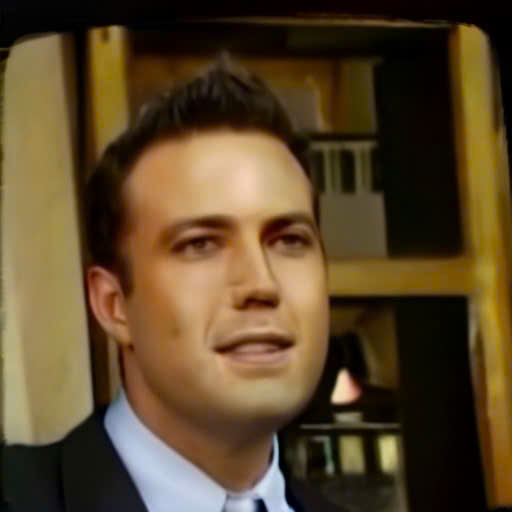} &
            \includegraphics[width=0.14\textwidth]{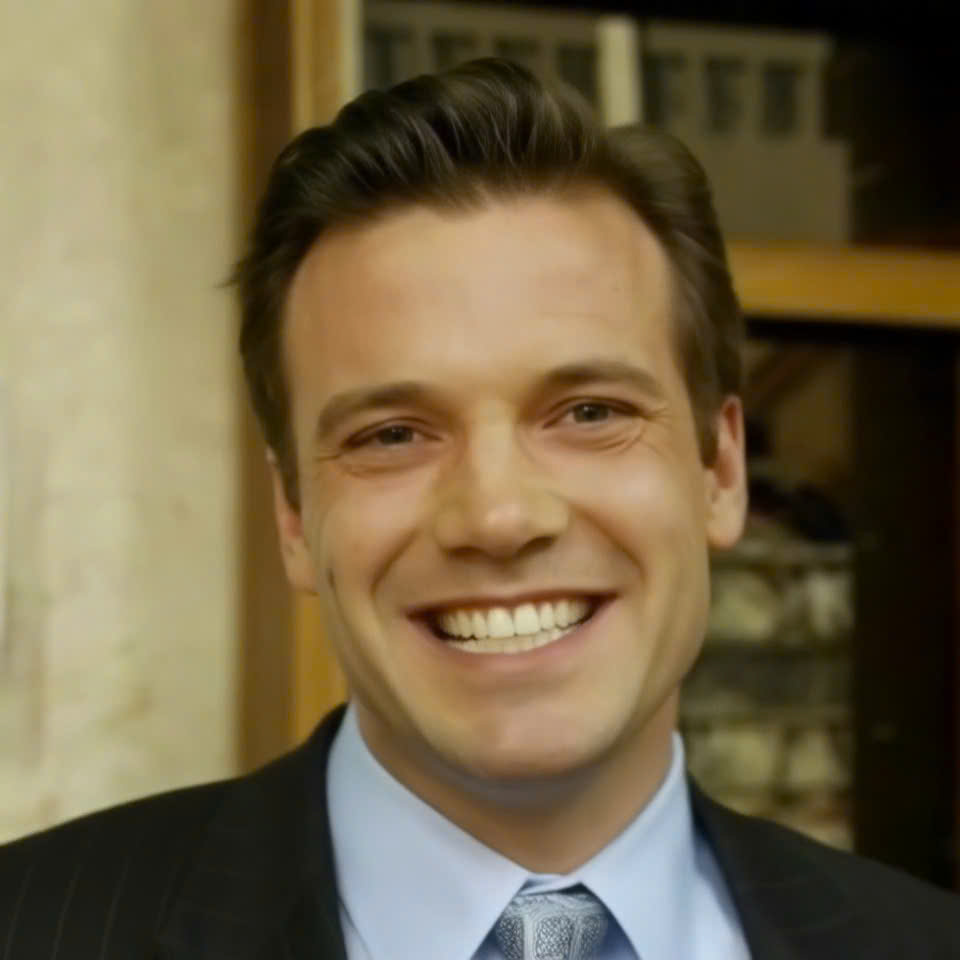}\\[-1pt]
            \rotatebox{90}{\scriptsize \textbf{Gaussian Blur}} &
            \includegraphics[width=0.14\textwidth]{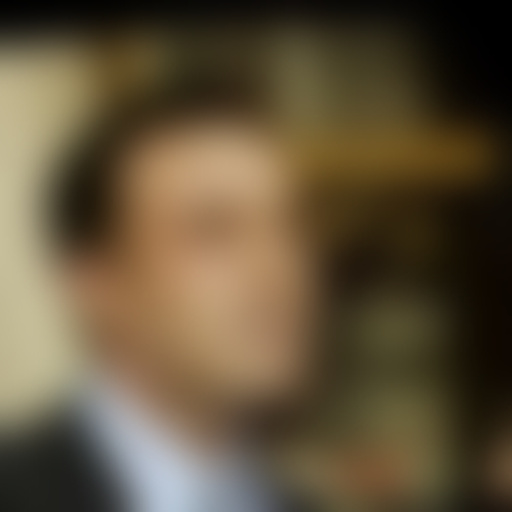} &
            \includegraphics[width=0.14\textwidth]{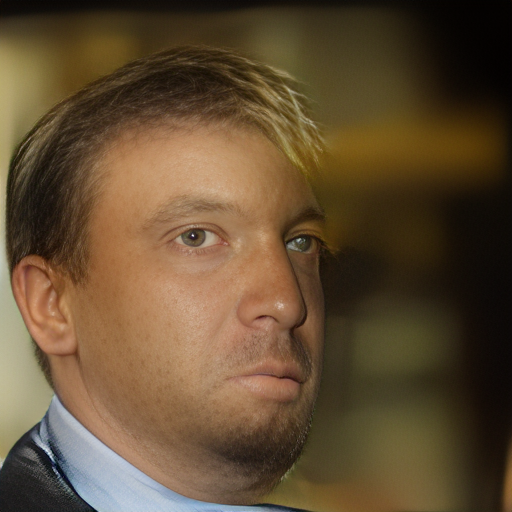} &
            \includegraphics[width=0.14\textwidth]{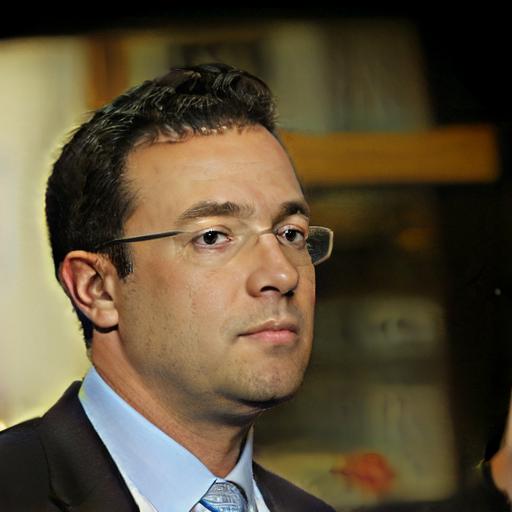} &
            \includegraphics[width=0.14\textwidth]{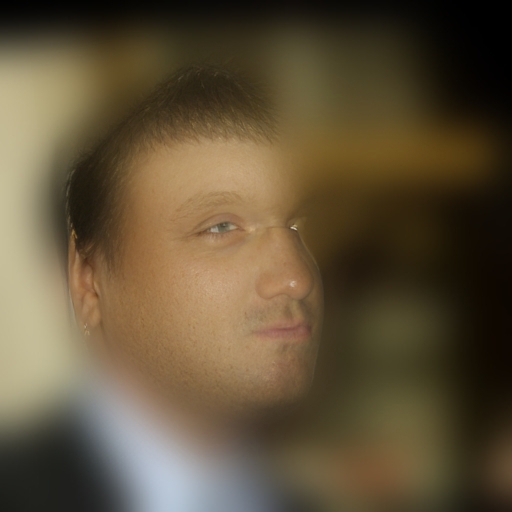} &
            \includegraphics[width=0.14\textwidth]{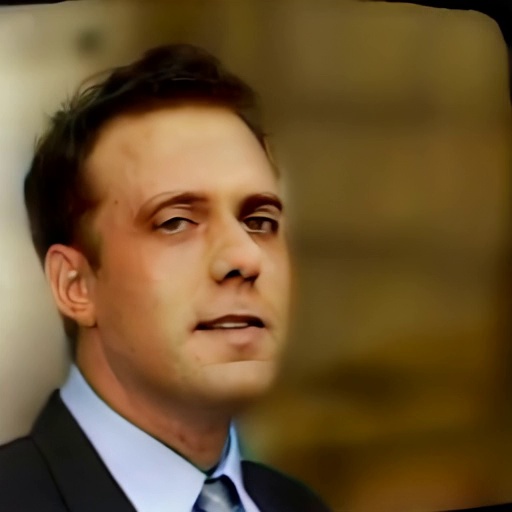} &
            \includegraphics[width=0.14\textwidth]{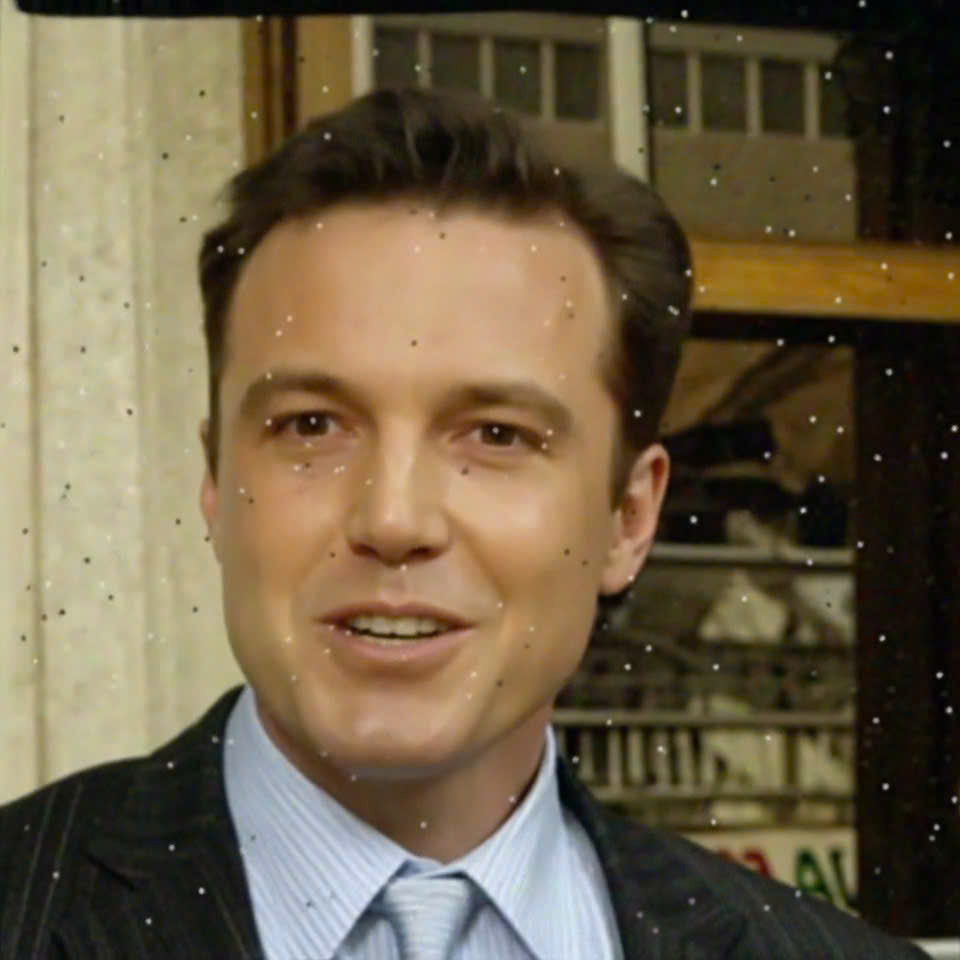} \\[-1pt]
            \rotatebox{90}{\scriptsize \textbf{Low-light}} &
            \includegraphics[width=0.14\textwidth]{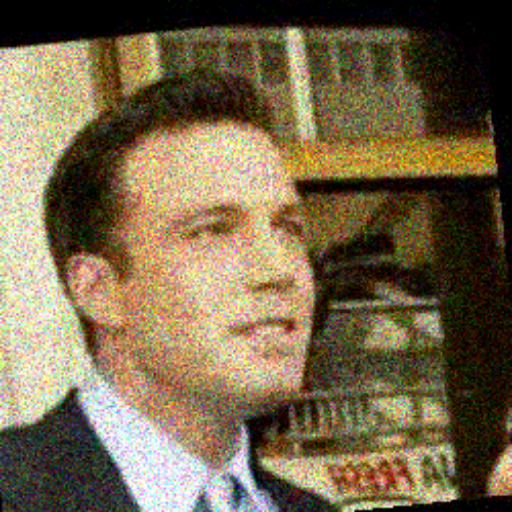} &
            \includegraphics[width=0.14\textwidth]{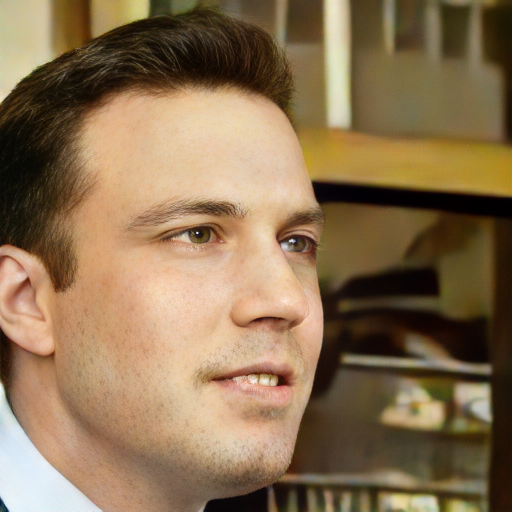} &
            \includegraphics[width=0.14\textwidth]{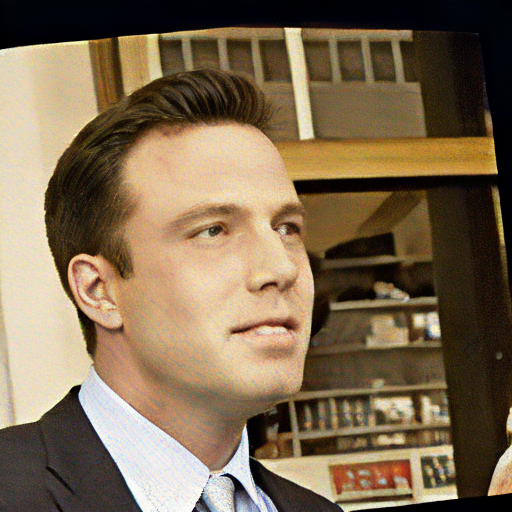} &
            \includegraphics[width=0.14\textwidth]{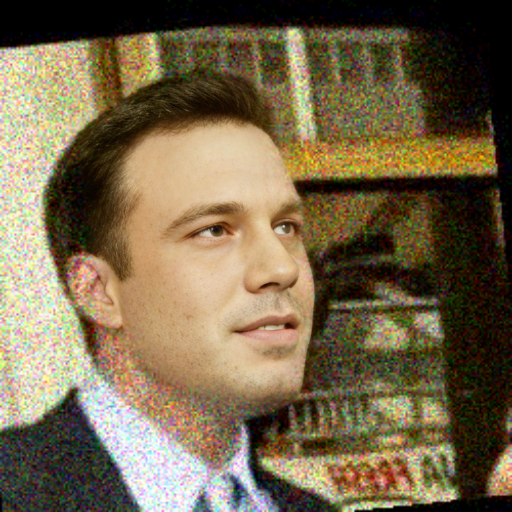} &
            \includegraphics[width=0.14\textwidth]{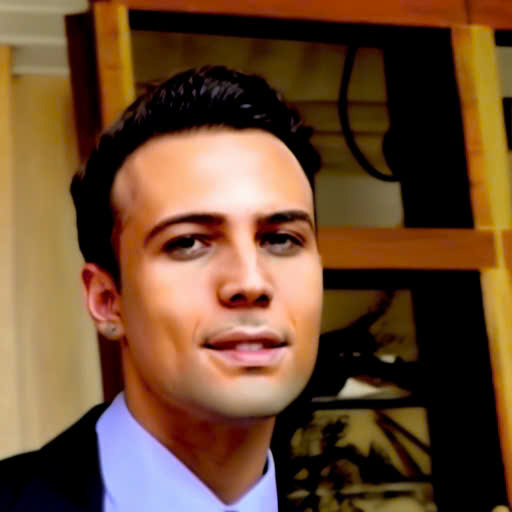} &
            \includegraphics[width=0.14\textwidth]{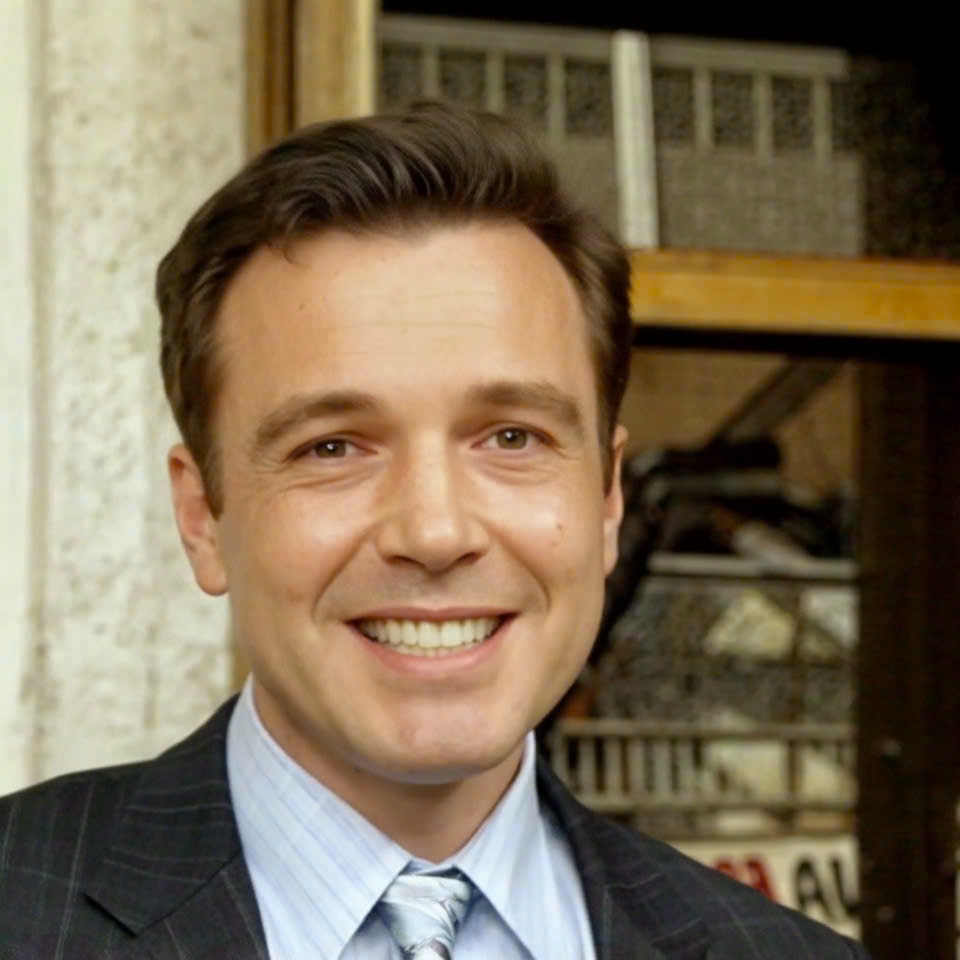} \\[-1pt]
            \rotatebox{90}{\scriptsize \textbf{Down-up Scale}} &
            \includegraphics[width=0.14\textwidth]{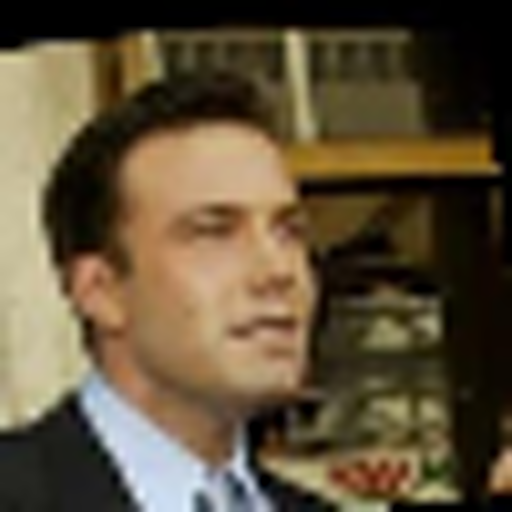} &
            \includegraphics[width=0.14\textwidth]{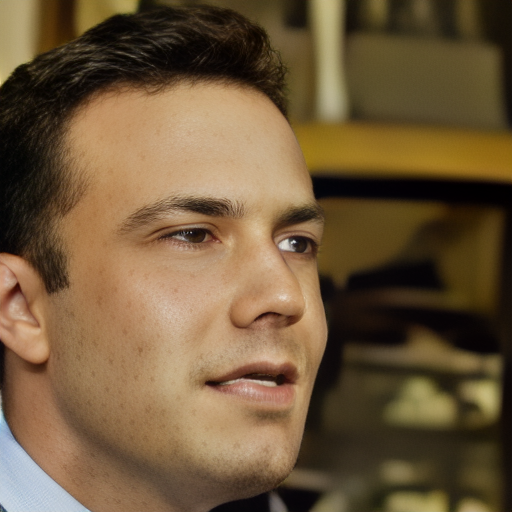} &
            \includegraphics[width=0.14\textwidth]{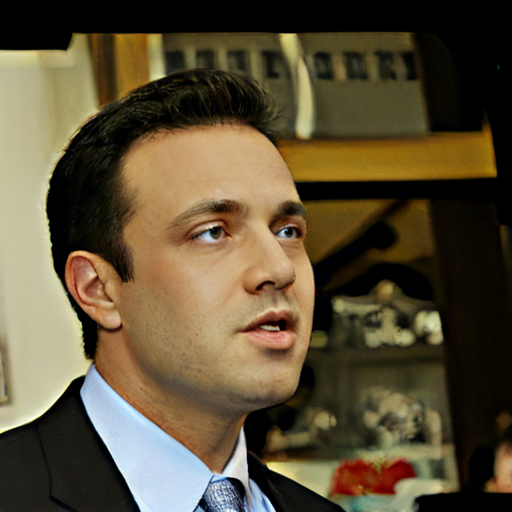} &
            \includegraphics[width=0.14\textwidth]{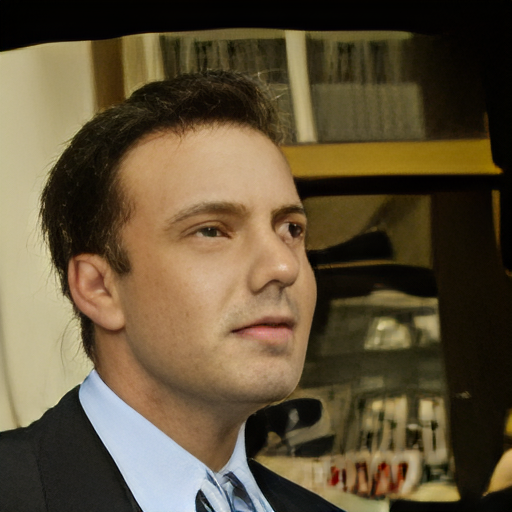} &
            \includegraphics[width=0.14\textwidth]{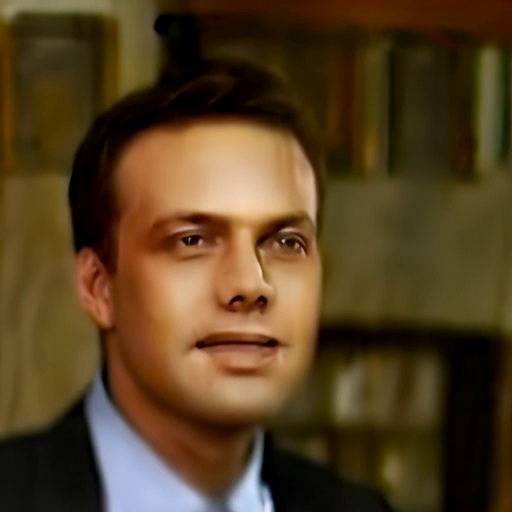} &
            \includegraphics[width=0.14\textwidth]{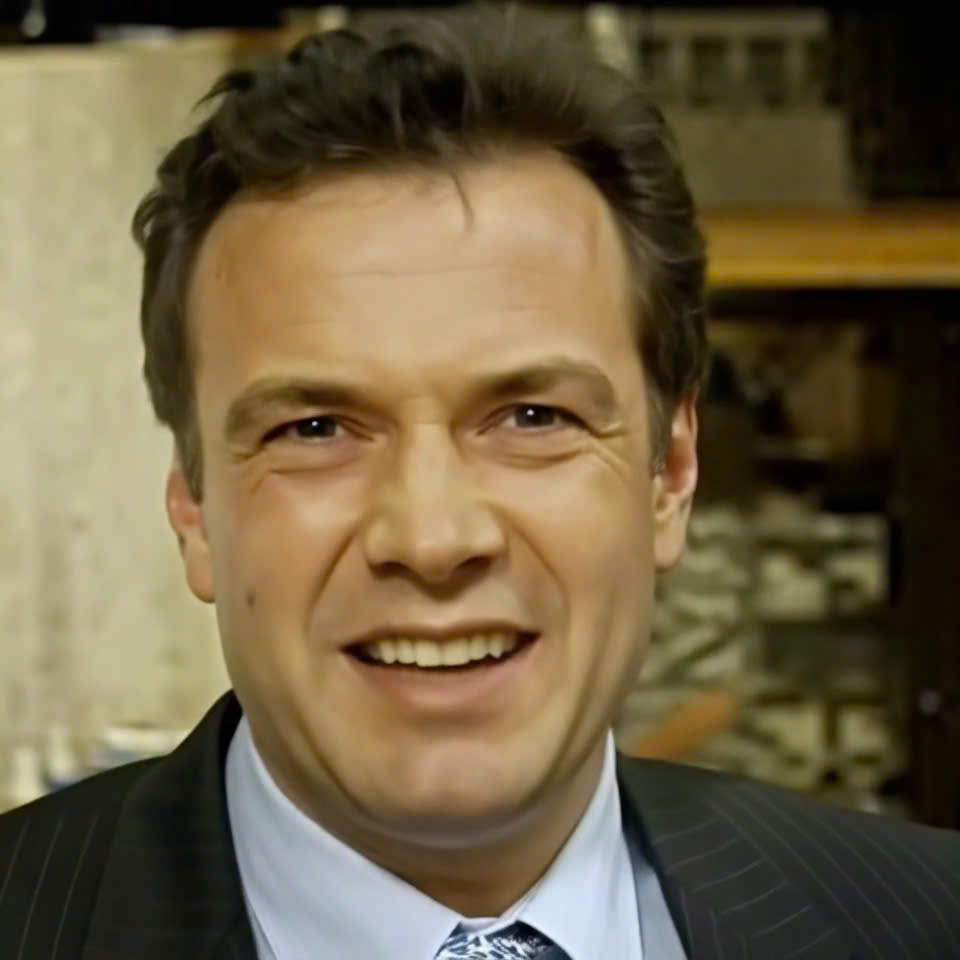} \\[-1pt]
            \rotatebox{90}{\scriptsize \textbf{Salt \& Pepper}} &
            \includegraphics[width=0.14\textwidth]{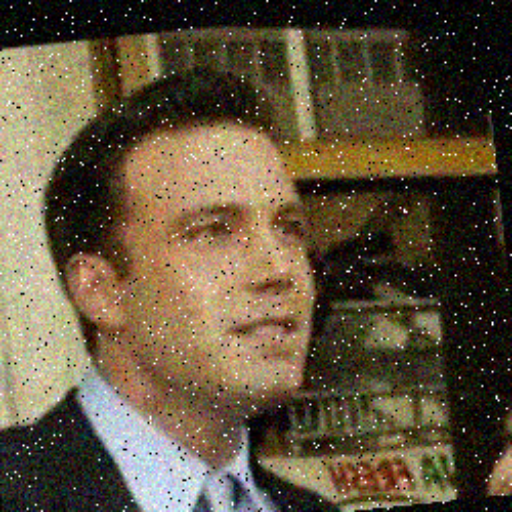} &
            \includegraphics[width=0.14\textwidth]{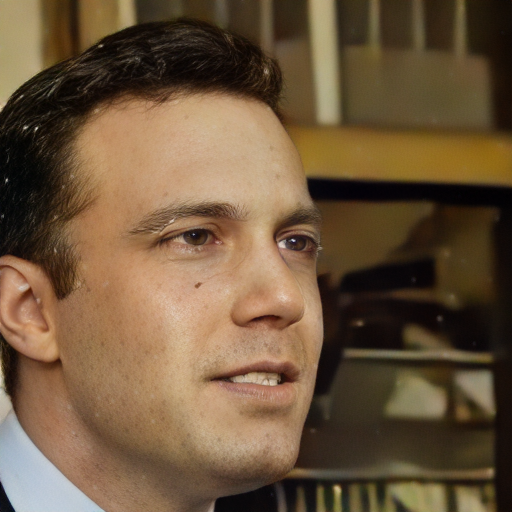} &
            \includegraphics[width=0.14\textwidth]{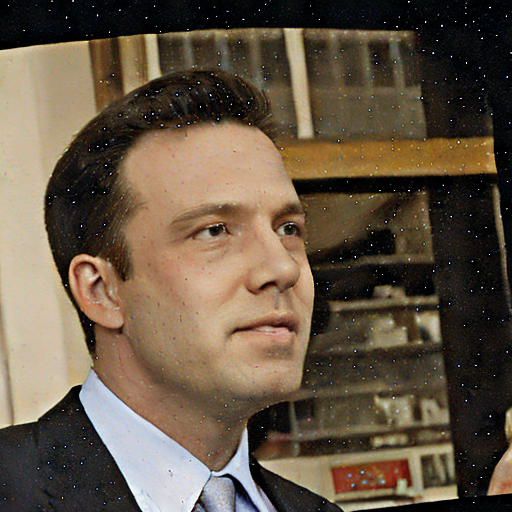} &
            \includegraphics[width=0.14\textwidth]{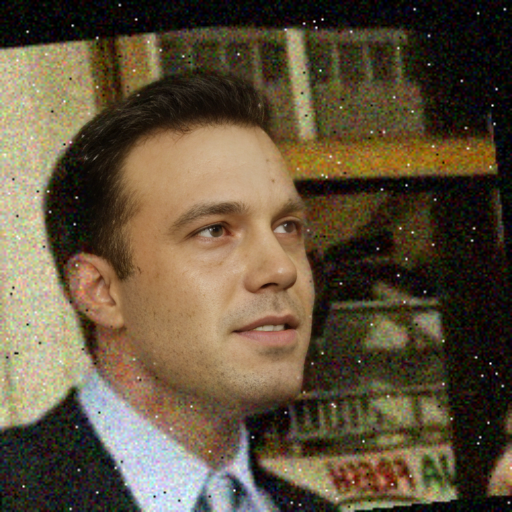} &
            \includegraphics[width=0.14\textwidth]{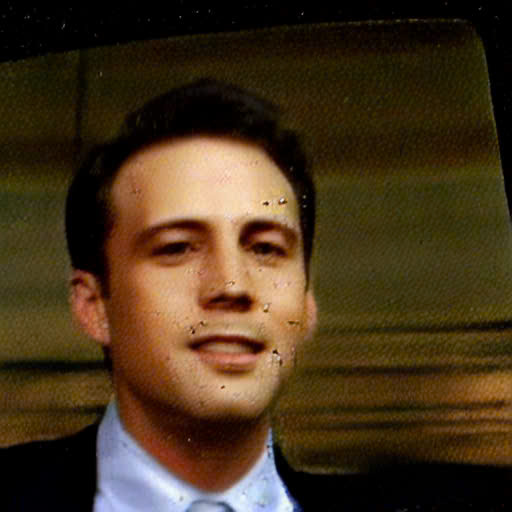} &
            \includegraphics[width=0.14\textwidth]{images/Results/Wan2.2/Ben_Affleck_SP.jpg} \\
        \end{tabular}
    \end{tabular}}
    \vspace{2mm}
    \caption{Representative outputs under the side-profile input protocol. The static restoration methods retain the input pose, whereas the Wan pipelines are prompted to rotate the head towards the camera and therefore return a pose-canonicalised facial hypothesis. The two output types are consequently not same-task reconstructions of one another, and the panels illustrate that difference directly}\label{fig:side_comparison}
\end{figure*}

We report the side-profile protocol as a separate application study rather than a second comparison of the same methods. Prompted to rotate the head towards the camera, the Wan pipeline operates as a pose-canonicalised identity-generation system, whereas the restoration models return the input pose. Since the reference is frontal by design, a frontalised output enjoys a structural advantage over a faithfully restored profile that owes nothing to identity recovery, and no value in these rows is marked as best for that reason. Figure \ref{fig:side_comparison} makes the difference in output character plain.

The lower panel of Table \ref{tab:auc_arcface} shows a similar shape to the frontal results with a systematic downward shift, consistent with side profiles offering less facial geometry to any verification system. The result worth drawing out is that pose canonicalisation carries no advantage under motion blur once the output budget is matched. At the severest level OSDFace reaches 0.847 against 0.838 for Wan 2.2. Under down-up scaling and low light OSDFace leads throughout, reaching 0.867 and 0.860 at the severest levels against 0.833 and 0.615. Only Gaussian blur shows a Wan advantage, and only at the two milder levels.

The natural reading of these rows follows from the deliberate change of pose. A recognition-friendly frontal hypothesis is easier for the embedding to match against a frontal reference than a faithfully restored profile would be, whatever either output owes to the degraded observation. This is a property of the pipeline as deployed and provides no evidence that more identity information has been recovered, which would require a same-pose comparison against a profile reference together with an independent estimate of the pose achieved.

\subsection{Recognition-backbone sensitivity}\label{sec:res-crossarch}

All results so far were obtained with a single recognition backbone. Since the choice of embedding is itself an experimental decision, we repeated the entire evaluation with FaceNet512. The qualitative pattern is preserved and the detail is not. Excluding salt-and-pepper noise as before, Wan 2.1 exceeds OSDFace in one of the twelve frontal cells and Wan 2.2 in four, with mean differences of $-0.042$ and $-0.031$, so the broad conclusion that generation holds no general advantage is reproduced. The size and in places the direction of individual comparisons nevertheless move. Under severe frontal motion blur the margin of the best Wan pipeline over OSDFace is 0.010 under ArcFace and 0.096 under FaceNet512, and the reduction caused by fixing the frame, which is systematic under ArcFace, does not appear on frontal input under FaceNet512 at all.

The observation is methodological. Which pipeline leads in a given cell, and by how much, depends in part on the representation used for scoring, which argues against drawing identity-preservation conclusions from a single architecture. We therefore rely only on the patterns that recur under both, namely the low-light advantage of restoration, the Gaussian-blur advantage of generation and the absence of a general advantage for either. The complete FaceNet512 table is given in Appendix \ref{app:facenet}, since its magnitudes are not comparable with those reported above.

\subsection{Conditioning and temporal interventions}\label{sec:res-interventions}

We turn to the two interventions of Section \ref{sec:interventions}. What follows are observations about the behaviour of the pipeline, not a causal account of how identity is represented inside the model.

\begin{table}[htbp]
\centering
\caption{Conditioning intervention results. Mean ArcFace cosine similarity between the generated output and the reference image of person A, averaged over the $n$ samples out of 100 in which a face was detected. A value of $n=0$ denotes complete detection failure across all samples, in which case the mean similarity is reported as zero}
\label{tab:latent_ablation}
\begin{tabular}{llcccc}
\toprule
Condition & Description & VAE & CLIP & Mean sim. & $n$ \\
\midrule
B0 & Full conditioning & Person A & Person A & 0.553 & 100 \\
B1 & Zeroed VAE latent & Zeroed   & Person A & 0.000 & 0   \\
B2 & Substituted VAE latent & Person B & Person A & 0.012 & 100 \\
B3 & Zeroed CLIP embedding & Person A & Zeroed   & 0.536 & 100 \\
B4 & Both streams zeroed & Zeroed   & Zeroed   & 0.000 & 0   \\
\bottomrule
\end{tabular}
\end{table}

\begin{figure*}[htbp]
\centering
\resizebox{0.95\textwidth}{!}{%
\setlength{\tabcolsep}{2pt}
\begin{tabular}{ccccccc}
\textbf{Input (degraded)} &
\textbf{B0 (full)} &
\textbf{B1 (zero VAE)} &
\textbf{B2 (VAE=person B)} &
\textbf{B3 (zero CLIP)} &
\textbf{B4 (zero both)} \\
\includegraphics[width=0.15\textwidth]{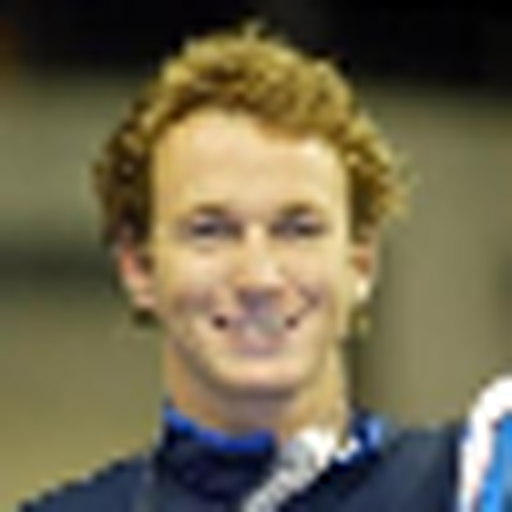} &
\includegraphics[width=0.15\textwidth]{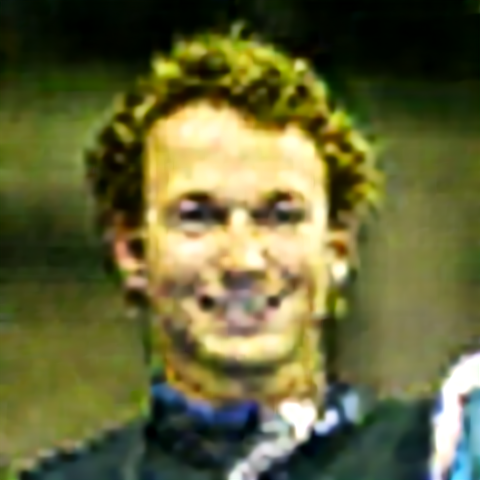} &
\includegraphics[width=0.15\textwidth]{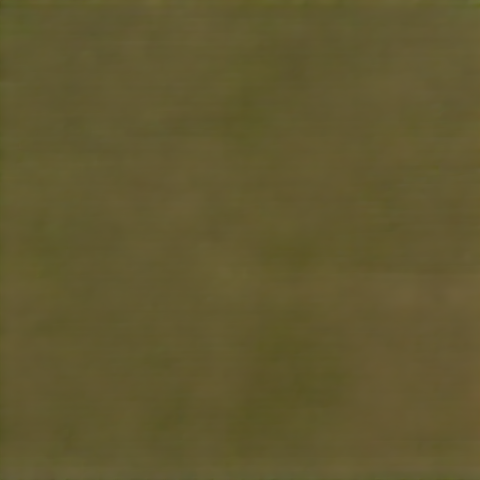} &
\includegraphics[width=0.15\textwidth]{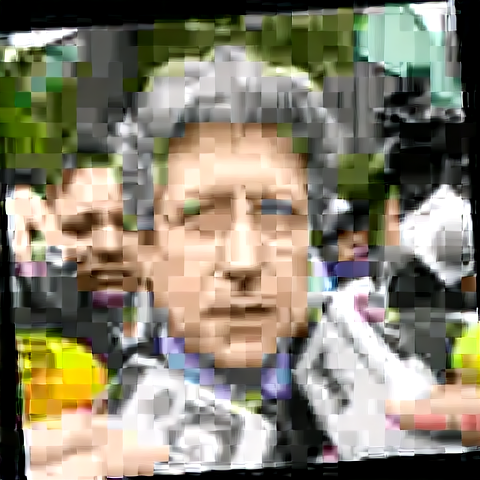} &
\includegraphics[width=0.15\textwidth]{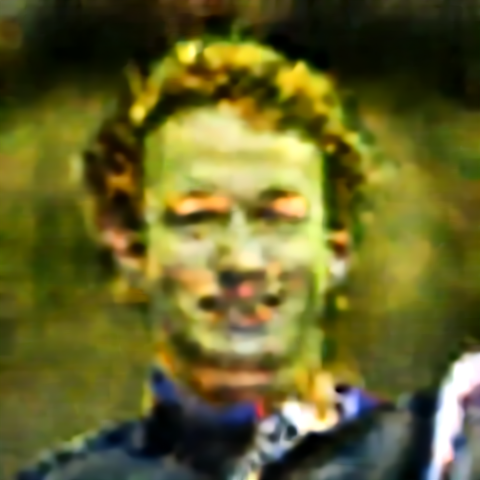} &
\includegraphics[width=0.15\textwidth]{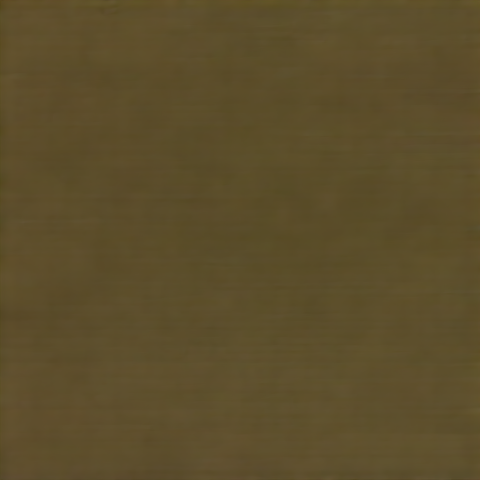} \\
\end{tabular}%
}
\caption{Qualitative outcome of the conditioning intervention on a representative sample under the frontal protocol with mild downsampling. Condition B0 retains both visual streams. Conditions B1 and B4 remove the variational autoencoder latent and produce output with no detectable facial structure. Condition B2 substitutes the latent with that of a second person while retaining the original CLIP embedding, and the output resembles the second person. Condition B3 removes the CLIP embedding, and the output retains facial structure while showing colour artefacts}
\label{fig:latent_ablation}
\end{figure*}

Three observations follow. First, removing the latent stream in conditions B1 and B4 prevented face generation across all 100 samples, no face being detected whether or not the CLIP embedding was retained. Replacing a latent tensor with zeros is an out-of-distribution intervention, so structural collapse establishes that the pipeline produces no face without this stream while revealing nothing about how identity is encoded when the stream carries a normal input.

Second, of the two streams the variational autoencoder produced much the stronger observed effect on identity, since substituting its latent with that of a second person while retaining the original CLIP embedding reduced mean similarity to the original person from 0.553 to 0.012. The representative example in Figure \ref{fig:latent_ablation} visually resembles person B, yet similarity to person B was never quantified across the 100 samples, so the experiment establishes that the output ceased to match the original identity and not that it acquired the substituted one.

Third, removing the CLIP embedding had a comparatively small effect, condition B3 reducing mean similarity only from 0.553 to 0.536 while the output retained the facial structure of the original person and acquired colour artefacts. Such a pattern is consistent with the latent stream carrying more of the information that fixes which face is generated and the CLIP stream contributing more to appearance quality, though a single intervention of this kind cannot establish that division. Similarity was measured against only one of the two candidate identities, zeroing an embedding alters the activation statistics the network expects as well as removing semantic content, and the streams were never varied independently under matched in-distribution inputs. A factorial identity swap across both streams, scored against references for both identities, would settle the question and is left to future work.

\begin{table}[htbp]
\centering
\caption{Temporal-length intervention results averaged over eight settings. Values are reported as $\mu \pm \Delta_{\mathrm{CI}}$, where $\Delta_{\mathrm{CI}} = (|\mathrm{CI}_{\mathrm{low}}-\mu| + |\mathrm{CI}_{\mathrm{high}}-\mu|)/2$. Identity measures and pairwise consistency are better when higher, while temporal standard deviation and absolute identity drift are better when lower. Bold marks the best value in each row in the direction indicated, and does not imply a statistically separated difference}
\label{tab:temporal_ablation}
\scriptsize
\setlength{\tabcolsep}{4pt}
\renewcommand{\arraystretch}{1.1}
\begin{tabular}{l cccc}
\toprule
\textbf{Metric} & \textbf{5} & \textbf{9} & \textbf{13} & \textbf{18} \\
\midrule
AvgEmbSim ($\uparrow$)
   & $0.068 \pm 0.013$
   & $\mathbf{0.131 \pm 0.018}$
   & $0.125 \pm 0.018$
   & $0.123 \pm 0.018$ \\
MeanFrameSim ($\uparrow$)
   & $0.056 \pm 0.011$
   & $\mathbf{0.121 \pm 0.017}$
   & $0.108 \pm 0.016$
   & $0.110 \pm 0.017$ \\
MinFrameSim ($\uparrow$)
   & $0.029 \pm 0.012$
   & $\mathbf{0.089 \pm 0.017}$
   & $0.055 \pm 0.017$
   & $0.054 \pm 0.017$ \\
TemporalStd ($\downarrow$)
   & $0.023 \pm 0.005$
   & $\mathbf{0.020 \pm 0.003}$
   & $0.031 \pm 0.003$
   & $0.029 \pm 0.004$ \\
PairwiseCons. ($\uparrow$)
   & $0.240 \pm 0.051$
   & $0.788 \pm 0.046$
   & $0.741 \pm 0.033$
   & $\mathbf{0.803 \pm 0.024}$ \\
AbsIdDrift ($\downarrow$)
   & $\mathbf{0.042 \pm 0.011}$
   & $0.044 \pm 0.009$
   & $0.059 \pm 0.010$
   & $0.068 \pm 0.011$ \\
\bottomrule
\end{tabular}
\end{table}

Three qualifications attach to Table \ref{tab:temporal_ablation} before its values are interpreted. The eight settings averaged together span two degradation families, two poses and two severities, and averaging may conceal effects running in opposite directions within a study whose central claim is degradation dependence. Pairwise consistency measures agreement among frames and can be high when every frame represents the same incorrect identity, so it describes coherence rather than correctness. Drift measured between first and last frames is insensitive to non-monotonic excursions in between.

With those qualifications in place, nine frames produced the strongest results among the lengths tested. Moving from five to nine gave the largest change across every identity measure, average embedding similarity rising from 0.068 to 0.131 and pairwise consistency from 0.240 to 0.788, and this configuration also recorded the lowest temporal standard deviation at 0.020, so very short sequences appear to leave the model with insufficient context to settle. Beyond nine frames the identity measures plateau or decline while absolute drift rises monotonically to 0.068 at eighteen frames. That configuration achieved higher pairwise consistency than the nine-frame one, 0.803 against 0.788, yet lower similarity to the reference, 0.123 against 0.131, and markedly lower worst-case frame similarity at 0.054 against 0.089, so longer sequences remained internally coherent while drifting from the reference identity. Since only four lengths were tested, these values identify no optimum.

\section{Discussion}\label{sec:discussion}

It is tempting to read a comparison of this kind as a contest between two paradigms, and to ask which of them preserves identity better. Our results do not support a verdict of that shape. Once every pipeline is allowed one candidate per input and performance is summarised without reference to a fixed threshold, OSDFace is the stronger system in the large majority of matched cells, and what remains for generation is confined to Gaussian blur and to ties under motion blur and down-up scaling. The more useful finding is that quite ordinary choices in how such a comparison is set up are capable of producing the opposite impression.

Four properties of the evaluation carry that weight, and each is worth separating because each is under an experimenter's control. The first is the output budget. A pipeline permitted eighteen candidates and a selection rule correlated with downstream success is not competing on equal terms with one permitted a single output, and we can put a figure on what that is worth, since roughly three-quarters of the motion-blur margin disappears when the frame is fixed. Any comparison between paradigms with different inference structures should either equalise the number of candidates or decompose the advantage explicitly, because reporting only the selected output invites an architectural interpretation of what may be an effect of repetition.

The second is the measure. A single raw cosine threshold cannot occupy the same position on two different score distributions, and in our hands the resulting F1 proved unstable to the point of moving by 0.67 in cells where the area under the curve moved by 0.0005. Threshold-dependent reporting is not merely imprecise in this setting, it is capable of reversing an ordering.

The third is the pose protocol, which constrains interpretation more sharply than any of the others. Under the side-profile protocol the system generated a pose-canonicalised facial hypothesis in place of a same-pose reconstruction, and the verification score records how well that hypothesis matches a frontal reference. With the output budget matched, even the apparent benefit of that canonicalisation under motion blur disappears, which suggests it too was largely a selection effect.

The fourth is the recognition architecture, and it carries the widest implications beyond this paper. Two competent embeddings, applied to identical outputs under an identical protocol, disagree about the size and in places the direction of individual comparisons, so any work reporting identity preservation from a single backbone risks reporting a property of the evaluator alongside a property of the system. The relation to existing evidence is specific. Ugail et al. \cite{ugail2026} evaluated diffusion-based preprocessing under both ArcFace and FaceNet512 and found directionally consistent improvement. Direction is consistent here too where corruption is substantial, and agreement that a pipeline helps under heavy corruption differs from agreement about which helps most.

Why the degradation families behave so differently is worth asking, though our experiments do not settle it. One possible explanation is informational, since motion blur is directional and leaves a partially structured trace whereas illumination loss combined with Poisson noise suppresses signal more uniformly. This study contains no latent-space analysis, however, and several alternatives fit equally well. The pipelines were trained on different degradation distributions, and differential sensitivity of the backbones themselves to blur and to illumination would shift scores independently of what any pipeline recovered. Whatever the mechanism, a practitioner gains more from knowing which corruption is present than from knowing which paradigm performed better on average.

Two findings stand apart from the comparison and we regard them as the more important of the paper. The first is that processing is not reliably beneficial. In nearly half of the mild-corruption comparisons that are free of any detection asymmetry, the unprocessed image outperformed the pipeline applied to it. Enhancement is therefore a conditional good, and an evaluation restricted to severe corruption, as most are, will overstate its value. The second is that verification compatibility and identity recovery are different things, and the gap between them is wide. At severe motion blur the best pipeline attains rank-1 identification of 0.220 and leaves 195 of 250 outputs closer to some other identity than to the correct one, while at mild degradation processing increases that attraction rather than reducing it. An output that passes a verification threshold may still be nearer to a stranger than to the person photographed.

That brings us to the principal risk in applying systems of this kind. Generated frames may contain plausible but unobserved facial detail, and a verification score cannot separate detail that was recovered from detail that was invented and happens to suit the reference. The identification results give that concern a measured form rather than leaving it as a caution. This study does not validate forensic use, and nothing in the results supports deploying generated facial hypotheses as evidence.

\section{Limitations and threats to validity}\label{sec:limitations}

Several constraints bound the interpretation of these results, and we indicate in each case what would resolve them.

The side-profile protocol involves an intentional transformation of pose and is reported as an application study rather than a method comparison. A fuller treatment would evaluate same-pose restoration against a pose-matched profile reference, compare canonicalisation against dedicated frontalisation methods, and report the pose achieved using an independent estimator. We have not run a pose-preserving generation control, so the contribution of frontalisation under that protocol is bounded but not isolated.

Verification compatibility is the object of study here and not complete visual or forensic fidelity. Structural and perceptual measures such as SSIM \cite{ssim} and LPIPS \cite{lpips} were not computed, and a high verification score is consistent with a reconstruction differing visibly from the original. Only synthetic degradations from a single corpus are studied, whereas real degraded imagery ordinarily combines several corruption processes at once, a gap the benchmark literature has documented \cite{zhangbenchmark}. Our graded families follow established robustness practice \cite{hendrycks2019} without reproducing compound structure, a constraint shared with other controlled evaluations of enhancement under forensically motivated degradation \cite{ugail2026}. Severity levels were also parameterised independently for each family rather than calibrated to comparable difficulty, so the weak absolute performance under Gaussian blur may reflect the chosen parameters.

Generation is stochastic and only one sequence per input was evaluated, so the reported values carry a component of sampling variability that the bootstrap over identities does not capture. Generating several sequences per input across a subset would separate generation variance from between-identity variance and establish whether the orderings reported here are stable across seeds. The salt-and-pepper family is a further exception, since the restoration inputs for that family differed from those supplied to the other pipelines. We therefore exclude it from every aggregate count and report it only for completeness.

On inference, no paired test of model differences was performed, so every comparative statement describes point estimates. The appropriate analysis resamples identities rather than pairs and reports an interval directly on the difference between two pipelines. The conclusions we draw are predominantly negative ones, for which comparing point estimates against marginal intervals is conservative, but the one positive claim that remains, namely the margin of 0.096 under FaceNet512 at severe frontal motion blur, is stated descriptively for that reason. Intervals are also reported as a symmetric half-width, which discards the asymmetry of the underlying percentile intervals, whose unrounded bounds are released with the results.

Two features of the conditioning intervention limit what may be concluded from it. Similarity was measured only against the original identity and not against the substituted one, and zeroing an embedding alters the activation statistics the network expects as well as removing semantic content. The temporal intervention likewise averages over eight heterogeneous settings rather than reporting them separately. Both extensions are reanalyses rather than new experiments and are left to future work.

Lastly, and most importantly for any applied use, generated frames may contain plausible but unobserved facial detail, and no measure reported here separates recovered from synthesised structure. The identification analysis of Section \ref{sec:res-identification} bounds the risk rather than eliminating it, since it establishes how often an output is nearer to a wrong identity without establishing why. Until such analyses are available these outputs should not be treated as evidence of identity where a false association would carry consequences.

\section{Conclusion}\label{sec:conclusion}

In this paper we have compared two inference paradigms for producing verification-relevant facial representations from severely degraded images. Blind face restoration, represented by GFPGAN, OSDFace and CodeFormer, returns a single restored image, while image-to-video generation, represented by Wan 2.1 and Wan 2.2, returns a short sequence from which one frame is taken. Both were evaluated on 250 identities from Labeled Faces in the Wild across five degradation families at three severity levels and two pose protocols, under two independent recognition backbones, with every cell scored against all cross-identity impostor pairs.

The main result we report here is that image-to-video generation holds no general advantage once each pipeline contributes one candidate per input, exceeding OSDFace in fourteen of ninety-six matched comparisons. Restoration is decisively stronger under severe low light, reaching an area under the curve of 0.838 against 0.628 on frontal input, while generation retains a modest edge under Gaussian blur at all three severities. Severe motion blur is a near tie at 0.858 against 0.848, and the wider margin that appears when generated sequences are scored on their best frame is traceable to selection, roughly three-quarters of it disappearing when the frame is fixed.

Two findings stand apart from that comparison. Processing is not reliably beneficial, since in forty-eight of one hundred and three mild-corruption comparisons free of any detection asymmetry the unprocessed image outperformed the pipeline applied to it, a proportion falling to four per cent at the severest level. And verification compatibility is not identity recovery, since rank-1 identification collapses to 0.220 at best under severe motion blur while 195 of 250 outputs lie closer to some other identity than to the correct one, with processing increasing that attraction at mild degradation rather than reducing it.

Stepping back from the particular systems, four evaluation choices shaped these results and would shape any comparison of the same kind. Which backbone scores the output, how many candidate outputs each pipeline may produce, whether the pose protocol holds the task fixed, and which severity regime is examined all bear on the ordering obtained, so a single ranking reported without fixing them describes the evaluation as much as the systems.

As for future work, priority lies with evaluation on authentic compound degradation, with a pose-preserving control that isolates the contribution of frontalisation, and with repeated generation seeds that would place the orderings reported here on a firmer inferential footing. Beyond that, analyses of what generated faces actually contain, including source-fidelity measures alongside the identification results reported here, would establish whether an output that verifies correctly does so because facial structure was recovered or because plausible detail was synthesised. That question matters most for any eventual applied use, and nothing in the present results answers it.

\begin{appendices}

\section{Cross-architecture results}\label{app:facenet}

Table \ref{tab:auc_facenet} reports the complete FaceNet512 evaluation. Magnitudes are not comparable with those of Table \ref{tab:auc_arcface}, since the two representations occupy different regions of the cosine scale, and the table is provided so that the directional agreement described in Section \ref{sec:res-crossarch} can be checked cell by cell.

\begin{table*}[htbp]
\centering
\caption{Area under the receiver operating characteristic curve under FaceNet512, reported for directional agreement only. Magnitudes are not comparable with Table~\ref{tab:auc_arcface}, since the two representations occupy different score ranges. Marking follows the convention of Table~\ref{tab:auc_arcface}}
\label{tab:auc_facenet}
\small
\renewcommand{\arraystretch}{1.08}
\setlength{\tabcolsep}{3.5pt}
\begin{adjustbox}{max width=\textwidth,center}
\begin{tabular}{llccccccc}
\toprule
\textbf{Degradation} & \textbf{Level} & \textbf{Clean source} & \textbf{Unprocessed} & \textbf{GFPGAN} & \textbf{OSDFace} & \textbf{CodeFormer} & \textbf{Wan 2.1} & \textbf{Wan 2.2} \\
\midrule
\multicolumn{9}{c}{\textit{Frontal input protocol}}\\
\midrule
\multirow{3}{*}{Motion Blur} & L1 & \fpm{0.995}{0.002} & \fpm{0.957}{0.011} & \bfpm{0.987}{0.006} & \fpm{0.986}{0.005} & \fpm{0.985}{0.004} & \fpm{0.982}{0.006} & \fpm{0.979}{0.006} \\
 & L2 & \fpm{0.995}{0.002} & \fpm{0.664}{0.033} & \fpm{0.921}{0.017} & \bfpm{0.928}{0.015} & \fpm{0.909}{0.018} & \fpm{0.924}{0.016} & \fpm{0.910}{0.018} \\
 & L3 & \fpm{0.995}{0.002} & \fpm{0.508}{0.036} & \fpm{0.684}{0.032} & \fpm{0.722}{0.032} & \fpm{0.639}{0.029} & \bfpm{0.818}{0.027} & \fpm{0.816}{0.026} \\
\midrule
\multirow{3}{*}{Down-Up Scaling} & L1 & \fpm{0.995}{0.002} & \fpm{0.957}{0.014} & \fpm{0.981}{0.009} & \bfpm{0.983}{0.005} & \fpm{0.980}{0.007} & \fpm{0.949}{0.014} & \fpm{0.976}{0.005} \\
 & L2 & \fpm{0.995}{0.002} & \fpm{0.757}{0.029} & \fpm{0.913}{0.018} & \bfpm{0.927}{0.014} & \fpm{0.894}{0.021} & \fpm{0.848}{0.024} & \fpm{0.889}{0.021} \\
 & L3 & \fpm{0.995}{0.002} & \fpm{0.537}{0.038} & \fpm{0.742}{0.032} & \bfpm{0.805}{0.027} & \fpm{0.718}{0.032} & \fpm{0.727}{0.030} & \fpm{0.762}{0.028} \\
\midrule
\multirow{3}{*}{Low-Light} & L1 & \fpm{0.995}{0.002} & \fpm{0.982}{0.007} & \bfpm{0.994}{0.002} & \fpm{0.984}{0.005} & \fpm{0.990}{0.004} & \fpm{0.952}{0.014} & \fpm{0.966}{0.013} \\
 & L2 & \fpm{0.995}{0.002} & \fpm{0.545}{0.034} & \fpm{0.900}{0.023} & \bfpm{0.905}{0.018} & \fpm{0.880}{0.027} & \fpm{0.792}{0.030} & \fpm{0.739}{0.032} \\
 & L3 & \fpm{0.995}{0.002} & \fpm{0.505}{0.033} & \fpm{0.547}{0.026} & \bfpm{0.796}{0.029} & \fpm{0.567}{0.011} & \fpm{0.613}{0.035} & \fpm{0.591}{0.037} \\
\midrule
\multirow{3}{*}{Gaussian Blur} & L1 & \fpm{0.995}{0.002} & \fpm{0.500}{0.036} & \fpm{0.676}{0.031} & \fpm{0.722}{0.032} & \fpm{0.525}{0.021} & \fpm{0.711}{0.033} & \bfpm{0.740}{0.030} \\
 & L2 & \fpm{0.995}{0.002} & \fpm{0.495}{0.036} & \fpm{0.616}{0.032} & \fpm{0.673}{0.031} & \fpm{0.471}{0.003} & \fpm{0.646}{0.034} & \bfpm{0.677}{0.033} \\
 & L3 & \fpm{0.995}{0.002} & \fpm{0.492}{0.037} & \fpm{0.561}{0.031} & \fpm{0.613}{0.032} & \fpm{0.500}{0.001} & \fpm{0.583}{0.035} & \bfpm{0.626}{0.035} \\
\midrule
\multirow{3}{*}{Salt \& Pepper} & L1 & \fpm{0.995}{0.002} & \fpm{0.992}{0.004} & \bfpm{0.995}{0.002} & \fpm{0.989}{0.003} & \fpm{0.992}{0.003} & \fpm{0.982}{0.009} & \fpm{0.983}{0.008} \\
 & L2 & \fpm{0.995}{0.002} & \fpm{0.985}{0.007} & \bfpm{0.994}{0.002} & \fpm{0.988}{0.004} & \fpm{0.993}{0.002} & \fpm{0.978}{0.008} & \fpm{0.978}{0.009} \\
 & L3 & \fpm{0.995}{0.002} & \fpm{0.973}{0.011} & \bfpm{0.993}{0.003} & \fpm{0.984}{0.005} & \fpm{0.991}{0.003} & \fpm{0.969}{0.013} & \fpm{0.977}{0.010} \\
\midrule
\multicolumn{9}{c}{\textit{Side-profile input protocol}}\\
\midrule
\multirow{3}{*}{Motion Blur} & L1 & \fpm{0.989}{0.004} & \fpm{0.926}{0.016} & \fpm{0.971}{0.008} & \fpm{0.971}{0.008} & \fpm{0.961}{0.009} & \fpm{0.953}{0.013} & \fpm{0.956}{0.012} \\
 & L2 & \fpm{0.989}{0.004} & \fpm{0.671}{0.032} & \fpm{0.865}{0.023} & \fpm{0.894}{0.020} & \fpm{0.863}{0.024} & \fpm{0.897}{0.020} & \fpm{0.873}{0.021} \\
 & L3 & \fpm{0.989}{0.004} & \fpm{0.534}{0.035} & \fpm{0.671}{0.031} & \fpm{0.757}{0.029} & \fpm{0.669}{0.028} & \fpm{0.775}{0.029} & \fpm{0.750}{0.032} \\
\midrule
\multirow{3}{*}{Down-Up Scaling} & L1 & \fpm{0.989}{0.004} & \fpm{0.939}{0.014} & \fpm{0.957}{0.015} & \fpm{0.973}{0.008} & \fpm{0.961}{0.013} & \fpm{0.920}{0.018} & \fpm{0.955}{0.011} \\
 & L2 & \fpm{0.989}{0.004} & \fpm{0.740}{0.028} & \fpm{0.881}{0.022} & \fpm{0.918}{0.017} & \fpm{0.872}{0.022} & \fpm{0.824}{0.026} & \fpm{0.867}{0.021} \\
 & L3 & \fpm{0.989}{0.004} & \fpm{0.556}{0.035} & \fpm{0.736}{0.031} & \fpm{0.805}{0.025} & \fpm{0.686}{0.031} & \fpm{0.684}{0.032} & \fpm{0.734}{0.033} \\
\midrule
\multirow{3}{*}{Low-Light} & L1 & \fpm{0.989}{0.004} & \fpm{0.957}{0.016} & \fpm{0.984}{0.007} & \fpm{0.975}{0.008} & \fpm{0.979}{0.008} & \fpm{0.939}{0.014} & \fpm{0.907}{0.025} \\
 & L2 & \fpm{0.989}{0.004} & \fpm{0.582}{0.034} & \fpm{0.853}{0.029} & \fpm{0.908}{0.016} & \fpm{0.842}{0.029} & \fpm{0.778}{0.030} & \fpm{0.642}{0.034} \\
 & L3 & \fpm{0.989}{0.004} & \fpm{0.513}{0.033} & \fpm{0.530}{0.020} & \fpm{0.800}{0.025} & \fpm{0.550}{0.006} & \fpm{0.620}{0.033} & \fpm{0.524}{0.036} \\
\midrule
\multirow{3}{*}{Gaussian Blur} & L1 & \fpm{0.989}{0.004} & \fpm{0.502}{0.037} & \fpm{0.640}{0.034} & \fpm{0.740}{0.028} & \fpm{0.530}{0.022} & \fpm{0.689}{0.034} & \fpm{0.712}{0.031} \\
 & L2 & \fpm{0.989}{0.004} & \fpm{0.497}{0.036} & \fpm{0.605}{0.032} & \fpm{0.678}{0.030} & \fpm{0.506}{0.004} & \fpm{0.636}{0.035} & \fpm{0.672}{0.032} \\
 & L3 & \fpm{0.989}{0.004} & \fpm{0.502}{0.036} & \fpm{0.579}{0.033} & \fpm{0.628}{0.031} & \fpm{0.495}{0.000} & \fpm{0.595}{0.035} & \fpm{0.596}{0.033} \\
\midrule
\multirow{3}{*}{Salt \& Pepper} & L1 & \fpm{0.989}{0.004} & \fpm{0.934}{0.021} & \fpm{0.988}{0.005} & \fpm{0.978}{0.007} & \fpm{0.983}{0.007} & \fpm{0.953}{0.015} & \fpm{0.982}{0.007} \\
 & L2 & \fpm{0.989}{0.004} & \fpm{0.908}{0.023} & \fpm{0.986}{0.006} & \fpm{0.975}{0.008} & \fpm{0.980}{0.009} & \fpm{0.948}{0.015} & \fpm{0.982}{0.008} \\
 & L3 & \fpm{0.989}{0.004} & \fpm{0.878}{0.026} & \fpm{0.978}{0.010} & \fpm{0.969}{0.009} & \fpm{0.978}{0.009} & \fpm{0.939}{0.016} & \fpm{0.971}{0.012} \\
\botrule
\end{tabular}%
\end{adjustbox}
\end{table*}

\end{appendices}

\section*{Acknowledgments}
The authors acknowledge the computational resources provided by the Centre
for Visual Computing and Intelligent Systems at the University of Bradford and by Posts and Telecommunications Institute of Technology, Vietnam. 

\section*{Data availability}\label{sec:data}
All code and supporting data generated for this study are openly available at \url{https://github.com/Yin-nt/identity-preservation-evaluation}. The released score files correspond exactly to the tables reported here. They contain the complete per-condition results for all five pipelines under both recognition backbones, including the area under the curve, the equal error rate, true accept rates at controlled false accept rates, rank-1 identification, the genuine-to-nearest-impostor margin and the per-cell detection and embedding failure counts. The repository provides the Labeled Faces in the Wild image identifiers used, the source and reference pair manifest for all 250 identities, the pose classifications and protocol assignments, the impostor assignments and the seeds governing them, the degradation implementations with their parameters, the complete model configurations and text prompts, the per-condition numerical results underlying every table, the indices of the selected representative frames, the record of face-detection failures, and the analysis code that reproduces the reported metrics and bootstrap intervals.

The original Labeled Faces in the Wild images are not redistributed. They are publicly available from the official distribution maintained by the University of Massachusetts Amherst and are described in the survey by Learned-Miller et al. \cite{lfw}, and the repository refers to them by identifier so that the exact evaluation set can be reconstructed.

\section*{Funding}\label{funding_}
No specific funding was received for this work.

\section*{Author information}\label{author_}
\subsection*{Authors and Affiliations}

Posts and Telecommunications Institute of Technology, Vietnam.\\
{\bf Yen Nguyen Thi}\\
{\bf Huyen Dao Thi}\\
{\bf Hieu Vu Dinh}\\
{\bf Cong Tran}\\
{\bf Nam Vu Hoai}\\
Centre for Visual Computing and Intelligent Systems, University of Bradford, United Kingdom.\\
{\bf Hassan Ugail}\\

\subsection*{Corresponding author}\label{cor_author_}
Correspondence to Hassan Ugail.

\subsection*{Contributions}\label{contributions_}
Y.N.T., H.D.T., H.V.D, C.T., N.V.H, and H.U. conceived the study, designed the evaluation protocol, conducted the computational experiments, analysed the results, and wrote the manuscript.

\section*{Declarations}\label{declarations_}

\subsection*{Ethical approval}\label{ethical_}
This study is a secondary analysis of the Labeled Faces in the Wild corpus, a public research dataset of facial photographs assembled from news images already in the public domain. No new human data were collected, no participants were recruited, and no individual was contacted or observed for the purposes of this work. Individual consent was not sought because the images were not gathered by the authors and the dataset is distributed for research use without identifying information beyond the publicly known names attached to each image.

\subsection*{Consent to participate}\label{consent_to_participate_}
Not applicable.

\subsection*{Consent to publish}\label{consent_to_publish_}
The figures in this paper reproduce identifiable facial photographs from the Labeled Faces in the Wild corpus, together with model outputs derived from them. No consent was obtained from the individuals depicted, since the dataset does not provide a mechanism for doing so. 

\subsection*{Competing interests}\label{conpeting_}
The authors declare no competing interests.

{\footnotesize
\setlength{\itemsep}{0pt}

}

\end{document}